\pdfoutput=1
\documentclass[3p,authoryear,times]{elsarticle}

\ifdefined\pdfminorversion\pdfminorversion=7\fi
\usepackage[T1]{fontenc}
\usepackage{amsmath,amssymb,booktabs,multirow,graphicx,array,tabularx}
\usepackage{microtype}
\usepackage[unicode,hidelinks]{hyperref}
\biboptions{round,sort}
\journal{ISPRS Journal of Photogrammetry and Remote Sensing}
\hypersetup{
  pdftitle={COS-GS: Cross-View Open-Vocabulary Semantic Gaussian Splatting for UAV Scene Understanding},
  pdfauthor={Wei Deng, Huifang Li, Huanfeng Shen, Yining Liu, Shujing Jiang},
  pdflang={en}
}

\begin{document}
\begin{frontmatter}

\title{COS-GS: Cross-View Open-Vocabulary Semantic\\
  Gaussian Splatting for UAV Scene Understanding}

\author[whu]{Wei Deng}
\author[whu]{Huifang Li\corref{corresponding}}
\ead{huifangli@whu.edu.cn}
\author[whu,gis,mapping]{Huanfeng Shen}
\author[shanghai,megacities]{Yining Liu}
\author[guangzhou]{Shujing Jiang}
\cortext[corresponding]{Corresponding author}

\affiliation[whu]{
  organization={School of Resource and Environmental Sciences, Wuhan University},
  city={Wuhan}, postcode={430079}, country={China}}
\affiliation[gis]{
  organization={Key Laboratory of Geographic Information System, Ministry of Education, Wuhan University},
  city={Wuhan}, postcode={430079}, country={China}}
\affiliation[mapping]{
  organization={Key Laboratory of Digital Mapping and Land Information Application, Ministry of Natural Resources, Wuhan University},
  city={Wuhan}, postcode={430079}, country={China}}
\affiliation[shanghai]{
  organization={Shanghai Surveying and Mapping Institute},
  city={Shanghai}, postcode={200063}, country={China}}
\affiliation[megacities]{
  organization={Key Laboratory of Spatial-temporal Big Data Analysis and Application of Natural Resources in Megacities, Ministry of Natural Resources},
  city={Shanghai}, postcode={200063}, country={China}}
\affiliation[guangzhou]{
  organization={Guangzhou Urban Planning \& Design Survey Research Institute},
  city={Guangzhou}, postcode={510000}, country={China}}

\begin{abstract}
Open-vocabulary 3D scene understanding allows users to locate objects in reconstructed scenes through natural-language queries.
In unmanned aerial vehicle (UAV) imagery, differences in viewpoint, scale, and occlusion often yield inconsistent segmentations of the same object.
Directly fusing these observations can spread query responses to neighboring objects and cause false positives in views where the target is absent.
We propose Cross-View Open-Vocabulary Semantic Gaussian Splatting (COS-GS), which links cross-view fusion, language calibration, and semantic decoding through sparse assignments of Gaussians to scene-specific codewords.
For each Gaussian, COS-GS selects visible observations by rendering contribution and learns fusion weights from cross-view redundancy and semantic consistency.
Each fused feature is a weighted combination of a few codewords, and the assignment weights also pool local appearance cues for each codeword.
COS-GS combines these cues with codeword co-occurrence on the same Gaussians to refine the text embedding and calibrate query--codeword similarities.
The same assignments map the calibrated responses back to the Gaussians, where the decoder adjusts foreground scores using the 3D response distribution and its projected coverage across fitting views.
With geometry and pretrained encoders fixed, we jointly optimize the scene codebook and semantic modules through differentiable rendering.
Region--text similarities from a remote-sensing vision--language model provide supervision without manually annotated masks.
Under a common evaluation protocol across seven UAV scenes, COS-GS achieves a mean intersection over union (mIoU) of $(39.93\pm0.18)\%$ for visible targets, exceeding the best baseline by 5.77 percentage points.
When targets are absent, false positives cover $5.05\%$ of valid pixels on average.

\end{abstract}


\end{frontmatter}
\thispagestyle{plain}

\section{Introduction}
\label{sec:introduction}

\begin{figure}[!t]
  \centering
  \includegraphics[width=0.95\linewidth]{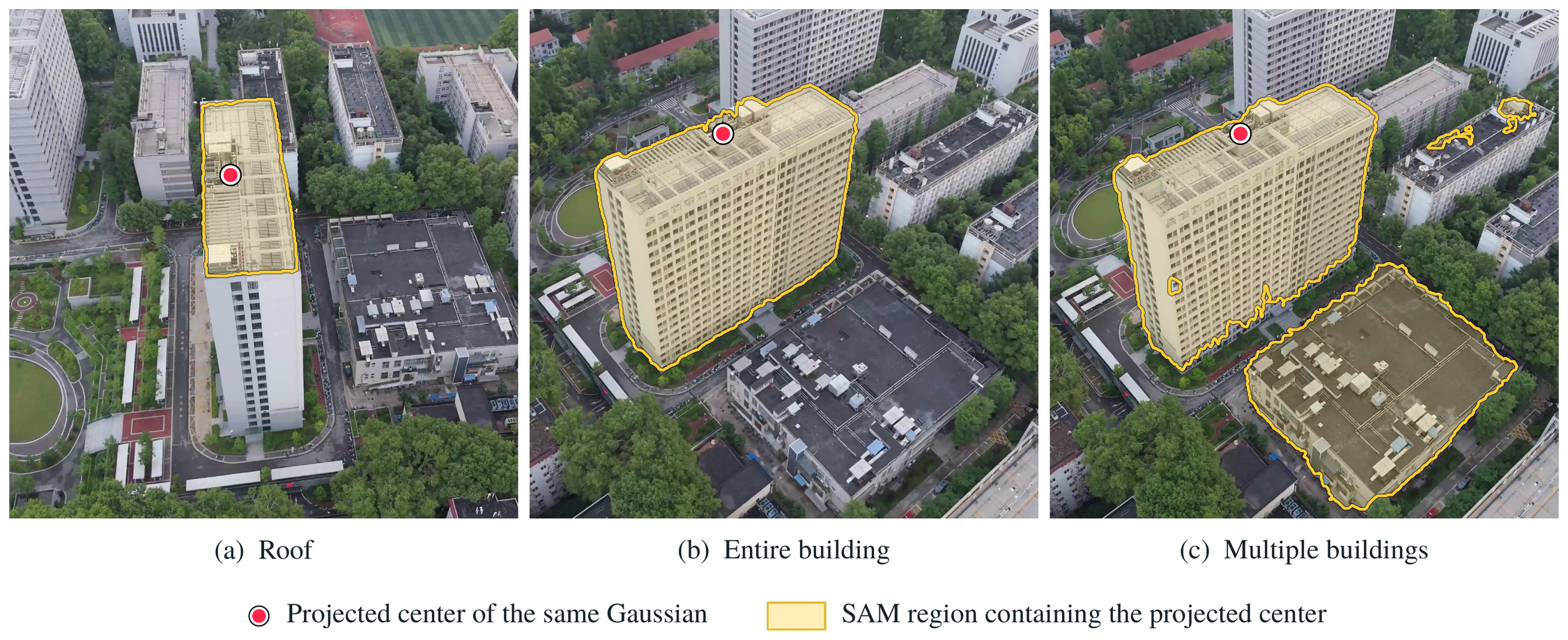}
  \caption[Regions associated with the same Gaussian across views]{UAV images of Wuhan University (WHU) Campus. The red dot marks the projected center of the same rooftop Gaussian. Yellow indicates the region containing that point at the default segmentation level of SAM~\citep{kirillov2023sam}. The region covers (a) the roof alone, (b) the entire building, and (c) multiple buildings. Panels (b) and (c) show consecutive frames.}
  \label{fig:whu-building-views}
\end{figure}

A single 3D reconstruction from unmanned aerial vehicle (UAV) imagery can support several surveys of the same area, each concerned with different features and boundaries. Consider the high-rise building in Fig.~\ref{fig:whu-building-views}. A query for ``building'' should include the roof and visible facades, whereas a query for ``roof'' places the segmentation boundary at the junction between the two. A fixed list of classes can rarely anticipate all the uses of a reconstruction. Open-vocabulary 3D scene understanding lets users specify targets in natural language and adapt their queries to the survey at hand.

Vision--language models learn semantic correspondences between images and text through contrastive learning~\citep{radford2021clip}. RemoteCLIP, GeoRSCLIP, and Git-RSCLIP also use aerial and satellite imagery paired with text to improve recognition in remote sensing~\citep{liu2024remoteclip,zhang2024georsclip,liu2025text2earth}. In 3D Gaussian splatting (3DGS), each Gaussian primitive has an explicit position in the scene~\citep{kerbl2023gaussians}. Associating image region features with these Gaussians makes it possible to render responses to a text query from different viewpoints~\citep{qin2024langsplat,li2025langsplatv2}. The quality of these responses depends on how well the segmented regions in each image correspond to physical objects in 3D.

In two consecutive frames (Fig.~\ref{fig:whu-building-views}(b) and (c)), the segment containing the same rooftop point expands from one building to several. When this grouping recurs, simply accumulating observations reinforces the boundary error and dilutes the evidence from the few views that separate the buildings.

Even when the regions agree across views, a text query may match several types of surface. Roofs and roads, for example, can be made of similar materials. In a sparse codebook representation of language features~\citep{li2025langsplatv2}, these surfaces may share some codewords. Interpreting a shared codeword at a particular location requires both the local appearance and the other codewords assigned there.

The number of Gaussians assigned to a roof remains fixed after reconstruction, yet its visible area can vary sharply. The roof may fill much of a nadir image. An oblique view may reveal only one corner, or a neighboring building may obscure the roof entirely. A foreground decision based solely on relative responses within one image may select a visually similar background even when the target is absent.

We propose Cross-View Open-Vocabulary Semantic Gaussian Splatting (COS-GS). Features fused across views determine which codewords represent each Gaussian and how much weight each codeword receives. These sparse assignments pool appearance information from Gaussians into codewords and map the calibrated text matching scores back to the Gaussians. During training, gradients from query rendering errors in views reserved for supervision follow the same assignments back to the fusion stage.

Our contributions are threefold.
\begin{enumerate}
  \item \textbf{Visibility-aware cross-view fusion (VRC).}
  We select visible observations by rendering contribution and learn adaptive weights from local view redundancy and semantic consistency. A separate subset of fitting views provides rendering supervision.
  \item \textbf{Codebook-guided language calibration (CLC).}
  We pool local appearance cues for each codeword and use codeword co-occurrence to adapt the query embedding to the scene.
  \item \textbf{Coverage-aware semantic decoding (CASD).}
  The query and local appearance guide codeword reweighting. The decoder calibrates Gaussian foreground scores using the 3D response distribution and projected coverage across views.
\end{enumerate}

We evaluate COS-GS on three scenes we acquired~\citep{deng2025depth} and four public scenes from UAVScenes~\citep{wang2025uavscenes}. We use all 2,750 images for geometric reconstruction. For the semantic stage, we use 2,445 fitting views and 305 evaluation views. With the raw query text encoded directly, COS-GS exceeds the best baseline by 5.77 percentage points in mIoU.

\section{Related work}
\label{sec:related_work}

\subsection{Open-vocabulary scene understanding in remote sensing}
\label{sec:related_regions}

CLIP uses contrastive learning to map images and text into a common feature space~\citep{radford2021clip}. To accommodate overhead views and variations in object scale, RemoteCLIP converts detection and segmentation annotations into captions and includes UAV imagery in training~\citep{liu2024remoteclip}. GeoRSCLIP and Git-RSCLIP learn correspondences between remote sensing images and text from RS5M and Git-10M, respectively~\citep{zhang2024georsclip,liu2025text2earth}.

Pixel-level segmentation requires both fine boundary detail and enough context to distinguish similar objects. SegEarth-OV upsamples features to recover boundaries and reduces the influence of global features on local responses~\citep{li2025segearthov}. Scene context and knowledge of class relationships can also inform the text representation. SCORE calibrates class embeddings using visual information from the entire image~\citep{huang2025score}. KG-OVRSeg draws on synonyms and hierarchical relations in a land cover knowledge graph to account for differences in terminology and classification granularity~\citep{huang2026kgovrseg}.

In aerial photogrammetry, camera projections allow predictions from multiple views to be combined at a common 3D location. \citet{alami2026aerial} project a point cloud into aerial images and label each point by voting across visible views and smoothing over its neighborhood. When registered imagery is unavailable, OpenUrban3D renders urban point clouds at multiple scales and viewpoints. It then back-projects regional vision--language features onto 3D points to supervise an open-vocabulary segmentation network~\citep{wang2026openurban3d}. As a UAV repeatedly observes the same object along a flight path, projection can also transfer variations in 2D segmentation boundaries into the 3D representation.

\subsection{3D language fields and semantic Gaussian representations}
\label{sec:related_fields}

Three-dimensional language fields associate 2D visual features with 3D locations through differentiable rendering. Early work adopted the volume rendering formulation of neural radiance fields~\citep{mildenhall2020nerf} to distill pretrained 2D features into 3D space~\citep{kobayashi2022distillation}. LERF also takes physical scale as an input to the language field and uses CLIP features from image patches at multiple scales to retrieve objects of different sizes~\citep{kerr2023lerf}.

In 3DGS, explicit primitives represent geometry and appearance~\citep{kerbl2023gaussians}. Each primitive can also carry semantic features or an instance identifier. Feature~3DGS extends the rendering channels of Gaussians to fit dense 2D feature maps directly~\citep{zhou2024feature}. Gaussian Grouping uses SAM masks~\citep{kirillov2023sam} to learn instance codes that are consistent across views~\citep{ye2025gaussiangrouping}. For multispectral remote sensing, SpectralGaussians combines appearance and segmentation information across bands to represent spectral and semantic information jointly in 3D~\citep{sinha2025spectralgaussians}.

Storing a high-dimensional language feature for every Gaussian is costly. LangSplat compresses CLIP features from a hierarchy of image regions with a scene-specific autoencoder and recovers the language features after rendering in a lower-dimensional space~\citep{qin2024langsplat}. LangSplatV2 introduces a shared scene codebook and optimizes sparse coefficients for each Gaussian to express its language feature as a weighted combination of a few codewords~\citep{li2025langsplatv2}. In COS-GS, we compute these coefficients from features fused across views. Query rendering errors in the supervision views can therefore guide both the codebook and the observation weights.

\subsection{Cross-view fusion of semantic features}
\label{sec:related_fusion}

Differences in segmentation granularity and boundaries across views affect feature distillation. GAGS adjusts the density of SAM prompt points according to viewing distance and favors segmentation levels that agree across views~\citep{peng2026gags}. Other approaches exploit spatial neighborhoods. LEGaussians adjusts the strength of smoothing according to semantic uncertainty~\citep{shi2024legaussians}, while FMGS constrains rendered language features using the similarity of DINO features at neighboring pixels~\citep{zuo2025fmgs}.

Visibility also provides a basis for aggregating 2D features directly on Gaussians. Occam's~LGS samples region features at the projected Gaussian center and averages them using the blending weights at that location~\citep{cheng2025occam}. Dr.~Splat extends the aggregation to the entire mask. It retains the largest contributors along each ray and aggregates features according to their accumulated contributions~\citep{kim2025drsplat}. To limit the influence of outliers, VALA selects visible Gaussians using cumulative rendering contributions and weight quantiles, then aggregates observations with a streaming weighted geometric median~\citep{wang2026vala}. For outdoor UAV scenes, OutLangSplat combines image semantics and local 3D structure within segmented regions. It iteratively adjusts view weights based on the sum and dispersion of pixel contributions and the consistency of features across views~\citep{yan2026outlangsplat}.

Rendering contributions quantify the influence of a Gaussian on individual pixels. Similar observations repeated along a flight path, however, may share the same semantic bias. We account for local redundancy when scoring observations and learn fusion weights from region--text similarities in views reserved for supervision.

\subsection{Open-vocabulary querying and semantic segmentation}
\label{sec:related_query}

Text can be matched to a 3D scene at the level of points, instances, or codewords. ConceptFusion integrates local and global visual features into a 3D map and matches text to individual points~\citep{jatavallabhula2023conceptfusion}. OpenMask3D first generates class-agnostic 3D instance masks and then pools CLIP features across views and scales for each instance~\citep{takmaz2023openmask3d}. In Gaussian scenes, OpenGaussian groups Gaussians through two-level quantization and associates the groups with 2D instance masks to obtain language features~\citep{wu2024opengaussian}. GALA learns paired instance and language codebooks and retrieves target semantics through cross-attention~\citep{alegret2026gala}.

Scene context can help calibrate text matching. In 2D remote sensing, SCORE derives this context from the entire image~\citep{huang2025score}. In 3D, Gaussians that share a codeword may differ in the other codewords assigned to them. We combine these co-occurrence patterns with the corresponding local appearance cues to provide scene context for text calibration.

Methods also differ in how they convert semantic matches into foreground masks. OutLangSplat renders features before classifying pixels~\citep{yan2026outlangsplat}, whereas Dr.~Splat selects Gaussians in 3D before projection~\citep{kim2025drsplat}. VALA compares both strategies within the same semantic field~\citep{wang2026vala}. When a query is first issued, GOI fits a semantic hyperplane to the results of 2D referring image segmentation and reuses it across views~\citep{qu2024goi}.

When the target is absent, a semantic field may still respond to similar background regions. LERF uses the maximum relevance over visible surfaces to determine whether the scene contains the target~\citep{kerr2023lerf}. ZeroSplat extends 3D referring segmentation to cases with zero, one, or multiple targets and evaluates whether the method returns an empty mask when no target is present~\citep{ding2026zerosplat}.

A UAV image typically covers only part of the survey area. A target present in the scene may therefore be entirely absent from the current view. We estimate the foreground extent from the fraction of Gaussians with high responses in 3D and their projected coverage across fitting views. We evaluate segmentation accuracy in target-present views and the area of false positives in target-absent views separately.

\section{Method}
\label{sec:method}

\subsection{Overview}
\label{sec:overview}

\begin{figure}[!ht]
  \centering
  \includegraphics[width=\linewidth]{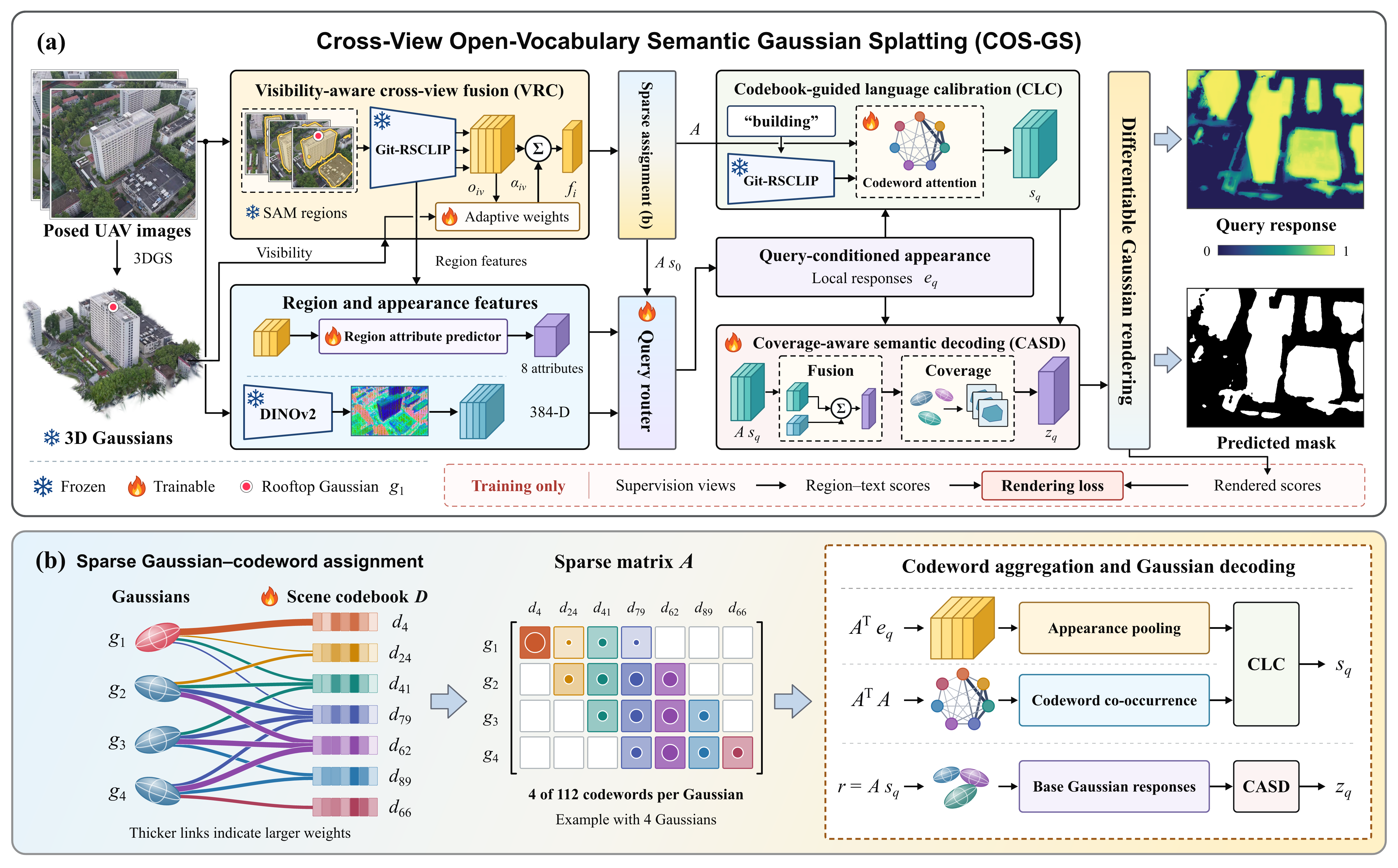}
  \caption[COS-GS and sparse Gaussian--codeword assignments]{COS-GS and sparse Gaussian--codeword assignments. (a) The query ``building'' at WHU Campus. Snowflakes and flames indicate frozen and trainable components, respectively, during semantic training. The dashed red box shows rendering supervision used only during training. (b) Sparse assignments of four Gaussians to seven codewords. The red ellipsoid $g_1$ corresponds to the rooftop Gaussian marked by a red dot in Fig.~\ref{fig:whu-building-views} and in (a). Thicker links and larger dots indicate higher weights. The assignments and prediction shown here use Git-RSCLIP with the four-template ensemble for both training and querying (seed 0).}
  \label{fig:framework}
\end{figure}

Given UAV images and camera parameters $\{(I_v,\Pi_v)\}_{v\in\mathcal V}$, COS-GS first reconstructs a 3D Gaussian scene $\mathcal G=\{g_i\}_{i=1}^N$ from all images~\citep{kerbl2023gaussians}. We then fix the geometry and appearance parameters and use only the fitting views to construct the 3D semantic field. As shown in Fig.~\ref{fig:framework}(a), for a text query $q$, the model estimates a vector of foreground scores $\mathbf z_q$, one per Gaussian, and renders a continuous response map for the target camera.

\clearpage

The roof Gaussian marked in red in Fig.~\ref{fig:framework} falls within segments of different sizes across views. VRC selects visible observations based on the Gaussian's rendering contribution in each view and learns adaptive fusion weights from view redundancy and semantic consistency. COS-GS represents the semantics of the Gaussian as a weighted combination of the four codewords in the scene codebook $D$ closest to the fused feature.

We collect the assignment weights in a sparse matrix $A$. Each row identifies the combination of codewords assigned to a Gaussian, and each column identifies the Gaussians that share a codeword (Fig.~\ref{fig:framework}(b)). Let $\mathbf e_q$ denote the appearance responses of the Gaussians and $\mathbf s_q$ the text matching scores of the codewords. The same matrix $A$ supports three operations for each query.
\begin{equation}
 \underbrace{A^\top\mathbf e_q}_{\text{pool responses by codeword}},
 \qquad
 \underbrace{A^\top A\vphantom{\mathbf e_q}}_{\text{measure codeword co-occurrence}},
 \qquad
 \underbrace{A\mathbf s_q}_{\text{map scores to Gaussians}} .
 \label{eq:bridge}
\end{equation}

Two networks shared across scenes use region attributes and scene statistics to determine $\mathbf e_q$. CLC pools these responses by codeword and uses codeword co-occurrence to refine the text embedding, yielding $\mathbf s_q$. CASD maps the codeword scores back to the Gaussians and estimates $\mathbf z_q$ from local appearance, the 3D distribution of responses, and their projected coverage across views.

During training, we render query responses in fitting views excluded from fusion. Region--text matching scores from a frozen vision--language model provide supervision. Because $A$ depends on both the fused features and the codebook, the rendering loss can also adjust the fusion weights of individual views.

\subsection{Visibility-aware cross-view fusion and sparse codebook representation}
\label{sec:vrc}

\noindent\textbf{Visibility screening and multiscale observations.}
A surface can be occluded even when the center of its Gaussian projects inside the image. Let $a_{iv}(\mathbf p)$ denote the product of the opacity of Gaussian $g_i$ and the value of its projected 2D kernel in view $v$ at pixel $\mathbf p$. Under front-to-back compositing, the contribution of $g_i$ to this pixel is
\begin{equation}
  w_{iv}(\mathbf p)=a_{iv}(\mathbf p)\prod_{j\prec_v i}\bigl(1-a_{jv}(\mathbf p)\bigr),
  \label{eq:contribution}
\end{equation}
where $j\prec_v i$ indicates that $g_j$ lies in front of $g_i$ along the ray.
We measure visibility by the rendering contribution $h_{iv}$ at the projected Gaussian center~\citep{cheng2025occam}. We retain a Gaussian only if its center projects inside the image and the Gaussian contributes to compositing.

For each fitting image, we extract region masks at four levels (default, small, medium, and large) using a frozen SAM (ViT-H)~\citep{kirillov2023sam}. We zero the pixels outside each mask, crop the masked region, and pad it to a square. A frozen Git-RSCLIP encoder~\citep{liu2025text2earth} produces a 1,024-dimensional unit vector for each region.
Let $\mathcal L_{iv}$ denote the levels with a valid mask at the projected Gaussian center and $\mathbf u_{ivl}$ the region feature at level $l$. We discard the observation if $\mathcal L_{iv}$ is empty. We aggregate the features using fixed weights $(\lambda_1,\lambda_2,\lambda_3,\lambda_4)=(0.05,0.15,0.30,0.50)$ in the order given above and compute the single-view observation $\mathbf o_{iv}$, semantic consistency across levels $Q_{iv}$, and confidence $c_{iv}$ as
\begin{equation}
  \mathbf o_{iv}=\mathcal N\!\left(\sum_{l\in\mathcal L_{iv}}\lambda_l\mathbf u_{ivl}\right),
  \qquad
  Q_{iv}=\frac{1}{|\mathcal L_{iv}|}\sum_{l\in\mathcal L_{iv}}[\mathbf u_{ivl}^{\top}\mathbf o_{iv}]_+,
  \qquad
  c_{iv}=\bigl(h_{iv}\,\Gamma_{iv}\,Q_{iv}\bigr)^{1/3},
  \label{eq:observation}
\end{equation}
where $\mathcal N(\cdot)$ denotes $\ell_2$ normalization and $[x]_+=\max(x,0)$. The geometric factor $\Gamma_{iv}$ uses relative depth and the distance from the projected center to the image boundary to downweight observations at extreme viewing distances or near image edges, where truncation can occur. We denote the views that pass the visibility and confidence checks by $\mathcal V_i$ (\ref{app:vrc}).

\noindent\textbf{Redundancy-aware cross-view fusion.}
To estimate redundancy among consecutive UAV images, we divide the sequence of fitting views into groups of eight frames. For Gaussian $g_i$, we count the observations in $\mathcal V_i$ that belong to the same group as $v$. This count $m_{iv}$ includes $v$ itself.

To reduce the influence of common scene features, we average the valid observations within each view and then average the resulting vectors with equal weights across views. This gives the scene mean $\bar{\mathbf o}$. Let $\tilde{\mathbf o}_{iv}=\mathbf o_{iv}-\bar{\mathbf o}$. We measure cross-view semantic consistency by comparing the centered observation in the current view with the sum of the centered observations in the remaining views,
\begin{equation}
  \rho_{iv}=\cos\!\left(\tilde{\mathbf o}_{iv},
          \sum_{u\in\mathcal V_i\setminus\{v\}}\tilde{\mathbf o}_{iu}\right),
  \label{eq:loo}
\end{equation}
where, for $|\mathcal V_i|<3$, we set $\rho_{iv}=0$. We standardize $\|\tilde{\mathbf o}_{iv}\|_2$ within view $v$ and clip the result to obtain a measure of feature distinctiveness $\delta_{iv}$. It quantifies how far the observation departs from the scene mean.

VRC adds a linear score to the output of a residual network and normalizes the scores across valid views of the same Gaussian. The fusion weights $\alpha_{iv}$ and fused feature are
\begin{equation}
 \begin{aligned}
 \boldsymbol\phi_{iv}&=(\log c_{iv},\,\log d_{iv},\,\log m_{iv},\,\rho_{iv},\,[\rho_{iv}]_+\delta_{iv})^\top,\\
 \ell_{iv}&=\boldsymbol\theta_{\mathrm v}^\top\boldsymbol\phi_{iv}
              +\gamma_{\mathrm v}\tanh\mathcal F_{\mathrm v}(\boldsymbol\phi^{\mathrm{res}}_{iv}),\\
 \alpha_{iv}&=\operatorname{softmax}_{v\in\mathcal V_i}(\ell_{iv}),\qquad
 \mathbf f_i=\mathcal N\!\left(\sum_{v\in\mathcal V_i}\alpha_{iv}\mathbf o_{iv}\right),
 \end{aligned}
 \label{eq:fusion}
\end{equation}
where $d_{iv}$ is the depth in camera coordinates and $\gamma_{\mathrm v}=0.85$ is the fixed residual amplitude. In the linear term, distinctiveness $\delta_{iv}$ affects the score only when $\rho_{iv}>0$. The residual network $\mathcal F_{\mathrm v}$ takes an input vector $\boldsymbol\phi^{\mathrm{res}}_{iv}$ that retains distinctiveness and consistency as separate variables alongside confidence, depth, and redundancy (\ref{app:vrc}). The query rendering loss supervises both branches.

\noindent\textbf{Scene codebook and sparse assignments.}
The codebook $D=[\mathbf d_1,\ldots,\mathbf d_K]^\top$ for each scene contains $K=112$ unit vectors with the same dimension as the region features.
To initialize the codebook, we fuse observations of sampled Gaussians using only the initial linear term in Eq.~\eqref{eq:fusion}. We draw the first codeword at random. For each subsequent draw, we sample a feature with probability proportional to its squared cosine distance to the nearest codeword already selected.
For each valid Gaussian $g_i$, the four codewords with the highest cosine similarity to $\mathbf f_i$ form the candidate set $\mathcal K_i$. The sparse assignment weights $A_{ik}$ and reconstructed feature $\widehat{\mathbf f}_i$ are
\begin{equation}
 A_{ik}=
 \begin{cases}
  \operatorname{softmax}_{k\in\mathcal K_i}\!\bigl(\tau_A\,\mathbf f_i^\top\mathbf d_k\bigr), & k\in\mathcal K_i,\\
  0, & k\notin\mathcal K_i,
 \end{cases}
 \qquad
 \widehat{\mathbf f}_i=\mathcal N\!\left(\sum_{k=1}^{K} A_{ik}\mathbf d_k\right),
 \label{eq:assignment}
\end{equation}
where the inverse temperature is $\tau_A=50$. Each forward pass recomputes $A$ from the current fused features and codebook. During backpropagation, the selected indices remain fixed, but the nonzero weights $A_{ik}$ are differentiable with respect to both $\mathbf f_i$ and $\mathbf d_k$. The rendering loss can therefore update the codebook and the observation weights jointly. In what follows, $\mathcal I$ denotes the set of valid Gaussians, and $A\in\mathbb R^{|\mathcal I|\times K}$ contains only the corresponding rows.

\subsection{Codebook-guided language calibration}
\label{sec:clc}

Roofs and facades may share some codewords. Both belong to the foreground for the query ``building'', whereas the query ``roof'' requires the model to distinguish them. CLC adapts the text embedding to the scene using the local appearance associated with each codeword and its co-occurrence with other codewords.

\noindent\textbf{Text matching and local appearance.}
We encode the raw query text $q$ with the frozen text encoder and normalize the embedding to obtain a unit vector $\mathbf t_q$. Some regions have high similarity to many different texts. To estimate this baseline response, all queries share 32 background reference terms describing common objects and scenes. Their unit text embeddings form the set $\mathcal B$. For a unit visual feature $\mathbf u$, the adjusted matching score is
\begin{equation}
 M(\mathbf u,\mathbf t_q)=\mathbf u^\top\mathbf t_q-b_{\mathcal B}(\mathbf u),\qquad
 b_{\mathcal B}(\mathbf u)=\frac{1}{\tau_B}\log\!\left(\frac{1}{|\mathcal B|}
          \sum_{\mathbf t\in\mathcal B}\exp(\tau_B\,\mathbf u^\top\mathbf t)\right),
 \label{eq:margin}
\end{equation}
where $\tau_B=60$. With $s_{0k}=M(\mathbf d_k,\mathbf t_q)$, the vector $\mathbf r_0=A\mathbf s_0$ gives the initial semantic responses of the Gaussians before language calibration.

Pixels within a segment share a region embedding even when their local textures differ. We associate local features from a frozen DINOv2 encoder (ViT-S/14)~\citep{oquab2024dinov2} with region--text matching scores to obtain two appearance responses. The broad response captures a wider spatial context. The local response uses small regions with high matching scores as appearance prototypes.

The region attribute network $\mathcal F_{\mathrm{attr}}$ predicts eight attributes from region features, including area, shape, position, and appearance consistency. Pooling these attributes according to each region's relevance to the query gives an estimate of the target's typical morphology. The query routing network $\mathcal F_{\mathrm{route}}$ uses these statistics and the distributions of the initial response $\mathbf r_0$ and both appearance responses to determine how to blend the broad and local responses into $\mathbf e_q$ (\ref{app:route}). Both networks are shared across scenes.

\noindent\textbf{Codeword co-occurrence graph and text calibration.}
All four Gaussians in Fig.~\ref{fig:framework}(b) use codeword $\mathbf d_{79}$, and the last three also share $\mathbf d_{62}$. The columns of $A$ allow us to pool appearance responses by codeword. Each Gaussian contributes to the co-occurrence of two codewords in proportion to the product of its assignment weights for that pair.
Let $N_k=\max\bigl(1,\sum_{i\in\mathcal I}A_{ik}\bigr)$ and $C=A^\top A$. We compute the mean $\mu_k$ and standard deviation $\sigma_k$ of the appearance responses for each codeword and the row-normalized transition matrix $P$ of the co-occurrence graph as
\begin{equation}
 \mu_k=\frac{(A^\top\mathbf e_q)_k}{N_k},\qquad
 \sigma_k=\sqrt{\frac{\sum_{i\in\mathcal I}A_{ik}e_{qi}^2}{N_k}-\mu_k^2},\qquad
 P_{kj}=\frac{C_{kj}}{\sum_{m=1}^{K} C_{km}},
 \label{eq:pooling}
\end{equation}
where $e_{qi}$ is the entry of $\mathbf e_q$ for Gaussian $i$. We retain the diagonal of $P$. Codewords that never share a Gaussian do not exchange information directly in this step, even if their features are similar. \ref{app:casd} gives the lower bounds on the variance and denominators.

For each query, we apply bounded standardization $Z(\cdot)$ across all codewords (\ref{app:casd}). Propagating the standardized appearance means over the co-occurrence graph gives $PZ(\boldsymbol\mu)$. The codeword attention network combines this signal with the initial matching scores $Z(\mathbf s_0)$ to predict attention weights $\boldsymbol\pi$ and a step size $\eta_q$. We update the text embedding in the direction from the codebook mean to the weighted mean of the query-relevant codewords and recompute the matching scores as follows.
\begin{equation}
 \begin{aligned}
 \boldsymbol\pi&=\operatorname{softmax}\!\left(\mathcal A_{\mathrm c}
              \bigl(Z(\mathbf s_0),\,PZ(\boldsymbol\mu)\bigr)\right),
 &\mathbf t'_q&=\mathbf t_q+\eta_q\,\mathcal N(D^\top\boldsymbol\pi-\bar{\mathbf d}),\\
 \mathbf s_q&=D\mathbf t'_q-\mathbf b_D,
 &\mathbf r&=A\mathbf s_q ,
 \end{aligned}
 \label{eq:clc}
\end{equation}
where $\bar{\mathbf d}$ is the mean of the scene codebook and $\mathbf b_D=(b_{\mathcal B}(\mathbf d_k))_{k=1}^K$. \ref{app:casd} describes the parameterization of $\mathcal A_{\mathrm c}$ and $\eta_q$.
Subtracting $\bar{\mathbf d}$ makes the update direction reflect how the query-relevant codewords differ semantically from the scene as a whole. Mapping the calibrated scores $\mathbf s_q$ back to the Gaussians yields the base response $\mathbf r$.

\subsection{Coverage-aware semantic decoding}
\label{sec:casd}

Gaussians on opposite sides of an object boundary may still have similar responses in $\mathbf r$ if they use similar combinations of codewords. CASD first uses local appearance to reweight the four candidate codewords. It then calibrates the foreground scores according to the 3D response distribution and projected coverage across views.

\noindent\textbf{Query-conditioned codeword weighting.}
We incorporate the small-region regression response into $\mathbf e_q$ to obtain the refined appearance response $\mathbf e'$ (\ref{app:route}). Let $\tilde s_{qk}=Z(\mathbf s_q)_k$. For Gaussian $g_i$, the weight of a codeword depends on its text matching score and the deviation of $e'_i$ from the codeword's mean appearance response $\mu_k$. For codewords with more consistent appearance, $\sigma_k$ is smaller, so a given deviation has a greater effect on the weight. Within the original candidate set $\mathcal K_i$, the adjusted weights satisfy
\begin{equation}
 B_{ik}(q)\propto A_{ik}\exp\!\left(\beta_1\zeta_q\!\left(
 \tilde s_{qk}-\frac{\beta_2(e'_i-\mu_k)^2}{|\beta_3|+\sigma_k^2}\right)\right),\qquad k\in\mathcal K_i,
 \label{eq:posterior}
\end{equation}
where $\beta_1,\beta_2,\beta_3$ are learnable parameters for each scene and $\zeta_q$ controls the magnitude of the adjustment (\ref{app:casd}). The normalized weights $B_{ik}(q)$ apply only to the current query. The assignment matrix $A$ remains unchanged.

For each candidate codeword, we convert the text score $s_{qk}$, the appearance deviation $E_{ik}$ from the codeword mean, and the contrast $L_{ik}$ between a small region and its surroundings into a foreground probability. Averaging these probabilities with weights $B_{ik}(q)$ and taking the logit gives the foreground log-odds
\begin{equation}
 z_i^*=\operatorname{logit}\!\left(\sum_{k\in\mathcal K_i} B_{ik}(q)\,
 \operatorname{sigm}\!\left(\theta_s s_{qk}+\theta_e E_{ik}+\theta_l L_{ik}+b_z\right)\right),
 \label{eq:mixture}
\end{equation}
where $\operatorname{sigm}(\cdot)$ is the sigmoid function. A lightweight residual network $\mathcal F_{\mathrm{res}}$ corrects $z_i^*$ for each Gaussian using cues that include local appearance differences and the concentration of codeword assignments.
At inference, rendering the full scene also requires scores for Gaussians without valid observations. We fill in these scores on three voxel grids from coarse to fine. At each level, we average the scores of observed Gaussians in the same voxel, weighting them by opacity. We denote the completed scores by $\tilde{\mathbf z}$ (\ref{app:casd}).

\noindent\textbf{High responses in 3D and projected coverage across views.}
The projected area of a roof varies with viewing distance and occlusion. To compare the fraction of high responses in 3D with that in the images, we define a differentiable soft fraction for any response vector $\mathbf v$,
\begin{equation}
 S(\mathbf v)=\frac{1}{|\mathbf v|}\sum_j\operatorname{sigm}\!\left(\exp(\kappa)(v_j-\tau)\right),
 \label{eq:support}
\end{equation}
where the threshold $\tau$ and log precision $\kappa$ are learnable. We use $p=S(\mathbf r)$ as the soft fraction of high responses in 3D and compute a reference fraction $p_{\mathrm{ref}}$ from the initial text matching scores alone.
The decoder parameter network $\mathcal F_{\mathrm{dec}}$ combines the two fractions, the mean base response, and the routing outputs to predict $\zeta_q$ in Eq.~\eqref{eq:posterior} and the weights and bias in Eq.~\eqref{eq:mixture}.

In image space, we normalize the projection of Gaussian attributes $\mathbf x$ by the accumulated rendering contribution. This gives the rendering operator
\begin{equation}
 \mathcal R_v(\mathbf x)(\mathbf p)=
  \frac{\sum_{i=1}^{N} w_{iv}(\mathbf p)x_i}{\max(\Omega_v(\mathbf p),\,\varepsilon_\Omega)},
 \qquad \Omega_v(\mathbf p)=\sum_{i=1}^{N} w_{iv}(\mathbf p),
 \label{eq:render}
\end{equation}
where $\varepsilon_\Omega=0.08$.
We select up to 24 evenly spaced fitting views and use Eq.~\eqref{eq:render} to render $\tilde{\mathbf z}$, $\mathbf e'$, and $\mathbf r$, setting $r_i$ to zero for unobserved Gaussians. Pooling the projected samples across views gives $\mathbf y_z,\mathbf y_e,\mathbf y_r$, respectively.
We take the geometric mean of the 3D and projected soft fractions, $p_{\mathrm{joint}}=\sqrt{p\,S(\mathbf y_r)}$, to account for both the proportion of Gaussians with high responses and the visible area they cover in the images.

\noindent\textbf{Multi-view coverage calibration.}
Even at the same coverage, the threshold separating foreground from background can vary. We partition the one-dimensional projected scores $\mathbf y_z$ into two clusters and, separately, into three. The three-cluster partition isolates intermediate responses. For each partition $j\in\{2,3\}$, we estimate projected coverage as the fraction of samples $A_j^{\mathrm{img}}$ in the cluster with the highest mean response. The midpoint $m_j$ and distance $\Delta_j$ between the two highest cluster centers describe the decision threshold and degree of separation, respectively.

The coverage calibration network $\mathcal F_{\mathrm{cal}}$ uses the routing outputs, joint soft fraction, and cluster statistics to adaptively combine the two partitions into a scene-wide threshold $m$ and separation $\Delta$. It also predicts an appearance mixing weight $\omega_{\mathrm{app}}$, a calibration gate $\beta_{\mathrm{gate}}$, and a log scale $\tau_{\mathrm{sc}}$.
Let $T(e'_i)$ denote the appearance response aligned to the scale of the foreground scores using the means and standard deviations of the projected samples. The final foreground score for each Gaussian is
\begin{equation}
 \begin{aligned}
 \hat z_i&=(1-\omega_{\mathrm{app}})\tilde z_i+\omega_{\mathrm{app}}T(e'_i),\\
 z_i(q)&=(1-\beta_{\mathrm{gate}})\tilde z_i+
 \beta_{\mathrm{gate}}\,\frac{\exp(\tau_{\mathrm{sc}})}{\Delta}\bigl(\hat z_i-m\bigr).
 \end{aligned}
 \label{eq:calibration}
\end{equation}
Both $\mathcal F_{\mathrm{dec}}$ and $\mathcal F_{\mathrm{cal}}$ learn bounded residuals relative to empirical baseline functions. \ref{app:casd} and Table~\ref{tab:networks} give the fixed parameters and network architectures. All views of the same query share the calibrated Gaussian scores $\mathbf z_q$, while projection and occlusion determine the visible extent in each view. For evaluation, we normalize each response map separately and extract the foreground (Section~\ref{sec:exp-setup}).

\subsection{Joint optimization and open-vocabulary inference}
\label{sec:optimization}

\noindent\textbf{Cross-view rendering supervision.}
During training, we divide the fitting views into three disjoint groups. We fuse semantic features from the observation views to construct the sparse assignments. The rendering supervision views provide region--text matching scores for the rendering loss. The monitoring views serve only to track training error. From a set of 64 generic visual descriptions, we randomly select 12 at each step. Training requires no manually annotated object masks.

For a rendering supervision view $v$, we use Eqs.~\eqref{eq:observation} and~\eqref{eq:margin} to compute the region--text matching score at each grid point $\mathbf p$, denoted by $Y_{\mathbf p q}=M(\mathbf o_v(\mathbf p),\mathbf t_q)$.
We render the locally decoded scores, appearance responses, and base responses of the sampled Gaussians on the same grid. We retain only points with valid region features and $\Omega_v(\mathbf p)>0.08$. From these samples, we estimate the calibration parameters and apply Eq.~\eqref{eq:calibration} to the rendered pixels to obtain predictions $P_{\mathbf p q}$.
We stop gradients through discrete clustering and the statistics used in $T$. Gradients flow through both the 3D and projected soft fractions.

\noindent\textbf{Joint optimization.}
The range of matching scores varies across queries. We supervise both the spatial distribution of standardized responses and the magnitudes of foreground probabilities.
Let $\mathcal S(\cdot)$ standardize valid samples per query, $\rho_{\mathrm{sL1}}(\cdot)$ denote the smooth $\ell_1$ loss, and $\langle\cdot\rangle_q$ denote the mean over sampled texts. We define the rendering loss as
\begin{equation}
 \begin{aligned}
 E_{\mathbf p q}&=\rho_{\mathrm{sL1}}\bigl(\mathcal S(P)_{\mathbf p q}-\mathcal S(Y)_{\mathbf p q}\bigr)
  +\gamma_{\mathrm p}\bigl(\operatorname{sigm}(P_{\mathbf p q})-\operatorname{sigm}(\tau_{\mathrm p}Y_{\mathbf p q})\bigr)^2,\\
 \mathcal L_{\mathrm{ren}}&=\left\langle
  \frac{\sum_{\mathbf p}\Omega_v(\mathbf p)E_{\mathbf p q}}{\sum_{\mathbf p}\Omega_v(\mathbf p)}
  \right\rangle_q ,
 \end{aligned}
 \label{eq:loss-render}
\end{equation}
where $\gamma_{\mathrm p}=0.15,\tau_{\mathrm p}=15$ are fixed. Weighting the loss by the accumulated rendering contribution $\Omega_v(\mathbf p)$ emphasizes regions well covered by the sampled Gaussians.

We combine the rendering loss with terms for codebook reconstruction, semantic alignment of individual Gaussians, region attribute regression, and regularization. The total loss is
\begin{equation}
 \mathcal L=\lambda_{\mathrm{ren}}\mathcal L_{\mathrm{ren}}
   +\mathcal L_{\mathrm{code}}+\mathcal L_{\mathrm{align}}+\mathcal L_{\mathrm{reg}}.
 \label{eq:loss}
\end{equation}
The reconstruction term $\mathcal L_{\mathrm{code}}$ penalizes errors in reconstructing the fused features. It gives less weight to cached samples assigned to frequent codewords, reducing the influence of common objects on the codebook. The alignment term $\mathcal L_{\mathrm{align}}$ aligns the base response of each Gaussian with the text matching score of its fused feature and constrains the matching scores of reconstructed features in the supervision view. The term $\mathcal L_{\mathrm{reg}}$ combines region attribute regression with regularization of observation scoring, query routing, and residuals. \ref{app:train} and Table~\ref{tab:hyperparams} give the definitions and weights.

We keep the scene geometry and pretrained encoders fixed throughout semantic training and load no weights from an existing semantic field. From the first step, Adam jointly updates the current scene codebook, VRC, CLC, CASD, and the two networks shared across scenes. After each step, we assign cached samples to the nearest codeword and apply a momentum update to each nonempty codeword using the mean feature of its assigned samples (\ref{app:train}).

\noindent\textbf{Open-vocabulary inference.}
We fix the parameters from the final epoch and repeat fusion using all fitting views to construct the sparse assignment matrix $A$ for the full scene. For a new query, we reuse $D$ and $A$ and recompute the appearance responses, language calibration, and coverage calibration to obtain foreground scores $\mathbf z_q$. For a new viewpoint with camera parameters $\Pi_v$, we simply render $\operatorname{sigm}\bigl(\mathcal R_v(\mathbf z_q)\bigr)$. This requires no feature extraction from the new view.

\section{Experiments}
\label{sec:experiments}

\subsection{Experimental setup and unified evaluation protocol}
\label{sec:exp-setup}

\noindent\textbf{Datasets and view splits.}
We evaluated COS-GS on three self-collected scenes (WHU Campus, Jiugong Mountain, and Jiedaokou)~\citep{deng2025depth} and four public scenes from UAVScenes (AM Town, AM Valley, HK Airport, and HK Island)~\citep{wang2025uavscenes}. For the self-collected scenes, we used the camera poses and focal lengths stored in COLMAP format and initialized the Gaussians from the corresponding sparse point clouds. For UAVScenes, we used the interpolated poses and focal lengths supplied with the dataset and sampled 300,000 points from each scene's Terra point cloud for initialization. We set the principal point to the image center.

All 2,750 images contributed to geometric reconstruction. After 30,000 optimization steps per scene, we fixed the geometry and appearance of the Gaussians. Both geometry optimization and semantic rendering used images at one quarter of the original width and height (Table~\ref{tab:exp-cost}). We resized the reference masks to this resolution using nearest-neighbor interpolation.

For semantic evaluation, we used all 70 annotated images from the self-collected scenes. Sampling every 8 frames starting with the first frame of each UAVScenes sequence yielded another 235 evaluation images. The remaining 2,445 views served as fitting views (Table~\ref{tab:datasets}). We reserved 40 rendering supervision views and 8 monitoring views per scene, leaving 2,109 observation views for fusion across the seven scenes. We used manual annotations only for evaluation.

We paired each evaluation view with the fitting view in the same scene whose camera center was closest in 3D Euclidean distance. Across the 305 pairs, the median angle between the optical axes was $0.80^\circ$ and the 90th percentile was $3.09^\circ$.

The 25 distinct English queries yielded 86 scene--query pairs, 54 of which had a visible target in at least one evaluation view. We evaluated every query in a scene's vocabulary on every evaluation image of that scene. Of the 4,550 view--query pairs, the target was visible in 1,426 and absent in 3,124. UAVScenes accounted for 3,099 of the target-absent pairs. The four scenes share a vocabulary of 18 classes, but only 4.81 classes were visible per evaluation image on average.

\clearpage
\begin{table}[!ht]
 \centering
 \caption{View splits, classes, and view--query pairs. For each scene, the number of pairs equals the number of evaluation views times the number of queried classes. A target is visible if at least one valid pixel in the image is labeled with the queried class and absent otherwise. A class is present in a scene if it is visible in at least one evaluation view.}
 \label{tab:datasets}
 \small
 \setlength{\tabcolsep}{2.5pt}
 \renewcommand{\arraystretch}{1.12}
 \begin{tabular*}{\linewidth}{@{\extracolsep{\fill}}llrrrrrrrr@{}}
 \toprule
 \multirow{2}{*}{Source} & \multirow{2}{*}{Scene} & \multicolumn{3}{c}{Images} & \multicolumn{2}{c}{Classes} & \multicolumn{3}{c}{View--query pairs} \\
 \cmidrule(lr){3-5}\cmidrule(lr){6-7}\cmidrule(l){8-10}
  & & Total & Fitting & Evaluation & Queried & Present & Total & Target visible & Target absent \\
 \midrule
 \multirow{3}{*}{Self-collected} & WHU Campus & 403 & 373 & 30 & 4 & 4 & 120 & 114 & 6 \\
 & Jiugong Mountain & 172 & 152 & 20 & 4 & 4 & 80 & 79 & 1 \\
 & Jiedaokou & 304 & 284 & 20 & 6 & 6 & 120 & 102 & 18 \\
 \midrule
 \multirow{4}{*}{UAVScenes} & AM Town & 500 & 437 & 63 & 18 & 13 & 1,134 & 330 & 804 \\
 & AM Valley & 452 & 395 & 57 & 18 & 8 & 1,026 & 245 & 781 \\
 & HK Airport & 480 & 420 & 60 & 18 & 12 & 1,080 & 348 & 732 \\
 & HK Island & 439 & 384 & 55 & 18 & 7 & 990 & 208 & 782 \\
 \midrule
 \multicolumn{2}{@{}l}{Total} & 2,750 & 2,445 & 305 & 86 & 54 & 4,550 & 1,426 & 3,124 \\
 \bottomrule
 \end{tabular*}
\end{table}

\noindent\textbf{Baselines.}
The 2D baselines segment each evaluation image directly. They include SAM paired with OpenCLIP~\citep{cherti2023openclip} or Git-RSCLIP~\citep{liu2025text2earth}, and APE~\citep{shen2024ape}.
The 3D baselines comprise LERF~\citep{kerr2023lerf}, Feature~3DGS~\citep{zhou2024feature} with LSeg~\citep{li2022lseg}, LangSplatV2~\citep{li2025langsplatv2}, Occam's~LGS~\citep{cheng2025occam}, Dr.~Splat~\citep{kim2025drsplat}, VALA~\citep{wang2026vala} and GOI~\citep{qu2024goi}. All methods used the same evaluation views and query vocabulary.

\noindent\textbf{Training.}
The main experiments used Git-RSCLIP (1,024 dimensions). We also evaluated an OpenCLIP configuration (ViT-B/16, LAION-2B, 512 dimensions). Both configurations encoded the raw text of 64 training descriptions, 32 background reference terms and the queries. Each scene codebook contained 112 codewords, with 4 selected per Gaussian. We trained jointly on all seven scenes for 4 epochs, visiting all 280 rendering supervision views once per epoch for a total of 1,120 steps (\ref{app:train}).

Table~\ref{tab:main-results} reports means over three random seeds for both COS-GS configurations and for LangSplatV2, Occam's~LGS and GOI with Git-RSCLIP. The other entries are from single runs.

\noindent\textbf{Response maps and evaluation metrics.}
For each view--query pair, we averaged the raw response map and its $29\times29$ local mean with equal weights, then applied min--max normalization over the image to obtain $u$. For 2D~SAM, we computed local means and normalized responses only within the union of the masks, setting scores elsewhere to zero. We transformed the response to $s=\min(1,\max(0,2u-1))$, selected pixels with $s>0.40$ as foreground and applied a $7\times7$ majority filter to obtain the binary mask. We excluded pixels marked as ignored only when computing the metrics.

When the target was visible, we computed intersection over union (IoU), F1 and boundary F1 from the binary masks. For boundary F1, we extracted boundaries with a $3\times3$ morphological gradient and matched predicted and reference boundaries in both directions within a $5\times5$ neighborhood. For average precision (AP), we ranked pixels by descending score $s$ before thresholding, grouped ties and weighted precision at each threshold by the corresponding increase in recall. We averaged each metric first over views in which the target was visible for a given query, then over the classes present in each scene and finally over the seven scenes with equal weights.

For each target-absent pair, we measured the fraction of valid pixels predicted as foreground. We averaged these fractions over the 3,124 target-absent pairs to obtain the mean pixelwise false-positive rate for absent targets (Absent~FPR). For experiments with multiple seeds, we computed each metric separately for each seed before averaging across seeds.

\clearpage
\subsection{Comparison with existing methods}
\label{sec:exp-main}

\noindent\textbf{Overall performance.}
Under the unified protocol, COS-GS + Git-RSCLIP achieved an mIoU of $(39.93\pm0.18)\%$, exceeding the strongest baseline, GOI + APE, by 5.77 percentage points (Table~\ref{tab:main-results}). Their boundary F1 scores were $30.88\%$ and $29.73\%$, respectively. Absent FPR was $5.05\%$ for COS-GS. Across the 15 baseline configurations, it ranged from $13.00\%$ to $38.84\%$.

\begin{table}[!htbp]
 \centering
 \caption{Segmentation results under the unified protocol (\%). Metrics for visible targets give equal weight to each scene. Absent FPR gives equal weight to each target-absent pair. For COS-GS, mIoU is the mean $\pm$ sample standard deviation over three seeds. Bold and underlined values denote the best and second-best results, respectively.}
 \label{tab:main-results}
 \small
 \setlength{\tabcolsep}{2.8pt}
 \renewcommand{\arraystretch}{1.05}
 \begin{tabular*}{\linewidth}{@{\extracolsep{\fill}}llccccccc@{}}
 \toprule
 \multirow{2}{*}{Method} & \multirow{2}{*}{Encoder} & \multicolumn{4}{c}{Target visible} & Target absent & \multicolumn{2}{c}{mIoU by dataset $\uparrow$} \\
 \cmidrule(lr){3-6}\cmidrule(lr){7-7}\cmidrule(l){8-9}
 & & mIoU $\uparrow$ & F1 $\uparrow$ & AP $\uparrow$ & Boundary F1 $\uparrow$ & Absent FPR $\downarrow$ & Self-collected & UAVScenes \\
 \midrule
 \multirow{2}{*}{2D SAM} & OpenCLIP & 21.51 & 27.67 & 35.38 & 20.19 & 22.76 & 32.22 & 13.47 \\
  & Git-RSCLIP & 23.69 & 30.51 & 38.32 & 22.09 & 29.42 & 34.67 & 15.46 \\
 2D APE & APE & 22.83 & 28.14 & 38.65 & 17.18 & 26.64 & 25.68 & \underline{20.70} \\
 \midrule
 LERF & OpenCLIP & 19.20 & 28.09 & 41.36 & 13.61 & 14.93 & 28.52 & 12.21 \\
 Feature 3DGS & LSeg & 29.10 & 34.66 & 41.31 & 21.66 & 13.00 & 50.93 & 12.73 \\
 \addlinespace[1.8pt]
 \multirow{2}{*}{LangSplatV2} & OpenCLIP & 25.46 & 31.95 & 39.14 & 19.91 & 18.90 & 42.12 & 12.97 \\
  & Git-RSCLIP & 28.57 & 35.76 & 43.14 & 20.53 & 18.02 & 43.66 & 17.24 \\
 \addlinespace[1.8pt]
 \multirow{2}{*}{Occam's LGS} & OpenCLIP & 25.84 & 32.51 & 40.27 & 20.46 & 21.69 & 42.62 & 13.26 \\
  & Git-RSCLIP & 29.10 & 36.59 & 43.95 & 21.58 & 22.93 & 43.41 & 18.37 \\
 \addlinespace[1.8pt]
 \multirow{2}{*}{Dr. Splat} & OpenCLIP & 22.51 & 29.35 & 38.13 & 18.36 & 19.67 & 35.58 & 12.71 \\
  & Git-RSCLIP & 28.96 & 36.60 & 44.60 & 21.82 & 23.78 & 42.84 & 18.55 \\
 \addlinespace[1.8pt]
 \multirow{2}{*}{VALA} & OpenCLIP & 24.84 & 31.61 & 40.06 & 19.50 & 18.01 & 40.79 & 12.88 \\
  & Git-RSCLIP & 28.53 & 36.07 & 43.96 & 20.85 & 19.63 & 42.69 & 17.90 \\
 \addlinespace[1.8pt]
 \multirow{2}{*}{GOI} & Git-RSCLIP & 28.52 & 35.76 & 42.80 & 22.59 & 26.02 & 43.60 & 17.20 \\
  & APE & \underline{34.16} & \underline{41.05} & \underline{47.68} & \underline{29.73} & 38.84 & \underline{58.47} & 15.93 \\
 \midrule
 \multirow{2}{*}{COS-GS} & OpenCLIP & $32.28\pm0.65$ & 38.39 & 44.19 & 26.86 & \underline{10.90} & 50.80 & 18.38 \\
  & Git-RSCLIP & $\mathbf{39.93\pm0.18}$ & \textbf{46.82} & \textbf{51.12} & \textbf{30.88} & \textbf{5.05} & \textbf{61.19} & \textbf{23.99} \\
 \bottomrule
 \end{tabular*}
\end{table}

With Git-RSCLIP, COS-GS outperformed Occam's~LGS and image-based 2D~SAM by 10.83 and 16.24 percentage points in mIoU, respectively. With OpenCLIP, COS-GS achieved an mIoU of $(32.28\pm0.65)\%$, 6.44 percentage points above Occam's~LGS with the same encoder.

\noindent\textbf{Variation across scenes and classes.}
COS-GS + Git-RSCLIP outperformed GOI + APE in mIoU in six of the seven scenes, trailing by 4.42 percentage points only at Jiugong Mountain (Table~\ref{tab:app-per-scene}). When we omitted each scene in turn and averaged the results over the remaining six, the advantage of COS-GS ranged from 4.53 to 7.46 percentage points.

Performance also varied substantially within scenes. At HK Airport, COS-GS achieved mean IoUs of $70.16\%$ for the airstrip and $70.77\%$ for green fields, compared with $11.59\%$ for sedans and $0.31\%$ for traffic barriers (Table~\ref{tab:app-queries}).

\clearpage
\begin{figure}[!ht]
  \centering
  \includegraphics[width=0.96\linewidth]{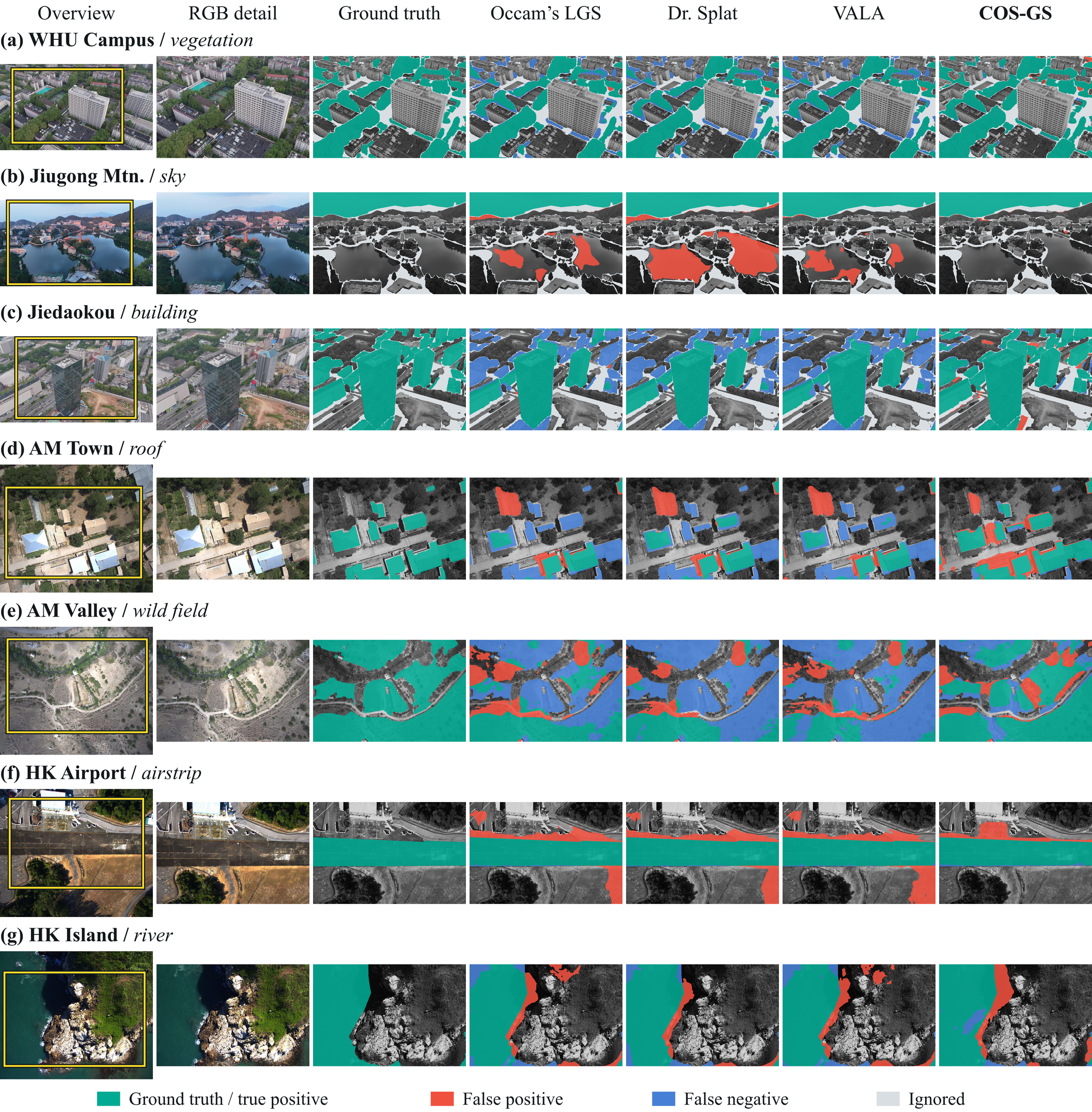}
  \caption{Segmentation of representative scene elements. Yellow boxes in the first column mark the enlarged regions. Teal denotes the reference foreground or true positives, vermilion false positives, blue false negatives and light gray ignored pixels. All four methods use Git-RSCLIP. COS-GS results are from seed 0. In the selected examples, the full-image IoU of COS-GS exceeds that of each baseline by at least 10 percentage points.}
  \label{fig:comp-error}
\end{figure}

\noindent\textbf{Segmentation of representative scene elements.}
Fig.~\ref{fig:comp-error} shows examples of improved target coverage across the seven scenes. In Jiedaokou, all four methods identify nearby high-rises, with most differences appearing in the distance and at image edges. At Jiugong Mountain, the sky and lake are similar in color. All three baselines label parts of the lake as sky, whereas COS-GS responds mainly above the ridge. At HK Airport, COS-GS retains most of the airstrip while reducing false positives on the surrounding ground.

\clearpage
\begin{figure}[!ht]
  \centering
  \includegraphics[width=\linewidth]{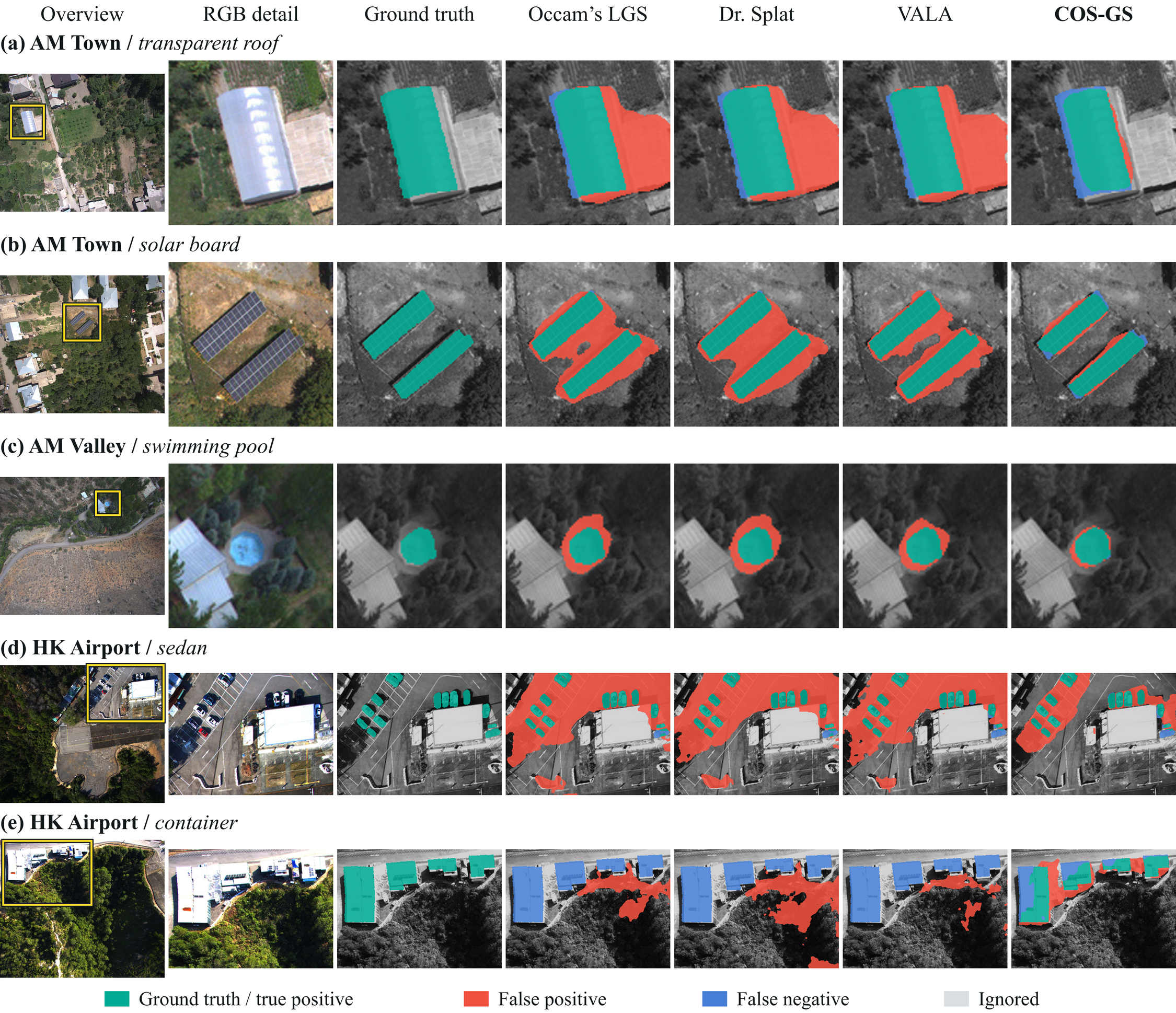}
  \caption{Close-ups of small targets and their surroundings. The rows show transparent roofs, solar panels, a swimming pool, sedans and containers. All methods use the same crop for each image. We selected views with relatively high full-image IoU for COS-GS. The encoder, seed and color scheme follow Fig.~\ref{fig:comp-error}.}
  \label{fig:small-targets}
\end{figure}

\noindent\textbf{Small targets and adjacent objects.}
In Fig.~\ref{fig:small-targets}, all three baselines locate the transparent roofs and solar panels in AM Town but include adjacent ground or gaps between panels in the foreground. COS-GS more clearly separates the two rows of panels. In AM Valley, the swimming pool occupies only $0.09\%$ of the valid image area, yet the boundary predicted by COS-GS follows the annotation more closely. In the HK Airport parking area, several methods still merge adjacent vehicles with the pavement.

\clearpage
\subsection{Ablation of the three modules}
\label{sec:exp-ablation}

Using the same text encoding as in the main experiments, we trained all eight combinations of VRC, CLC and CASD (Table~\ref{tab:ablation}). The base model retains the sparse codebook representation and background-corrected matching. Without VRC, all valid projections receive equal weight. Without CLC, the original text embedding is matched directly to the codewords. Without CASD, a fixed base decoder replaces query-dependent codeword reweighting, spatial completion and coverage calibration.

\begin{table}[!ht]
 \centering
 \caption{Module ablations with Git-RSCLIP (\%). A check mark ($\checkmark$) indicates an active module and a dash (--) an inactive one. The first and last rows give the base and full models, respectively. We trained each configuration independently three times. Bold indicates the best result in each column.}
 \label{tab:ablation}
 \small
 \setlength{\tabcolsep}{2.6pt}
 \renewcommand{\arraystretch}{1.09}
 \begin{tabular*}{\linewidth}{@{\extracolsep{\fill}}cccccccccc@{}}
 \toprule
 \multicolumn{3}{c}{Active modules} & \multicolumn{4}{c}{Target visible} & Target absent & \multicolumn{2}{c}{mIoU by dataset $\uparrow$} \\
 \cmidrule(r){1-3}\cmidrule(lr){4-7}\cmidrule(lr){8-8}\cmidrule(l){9-10}
 VRC & CLC & CASD & mIoU $\uparrow$ & F1 $\uparrow$ & AP $\uparrow$ & Boundary F1 $\uparrow$ & Absent FPR $\downarrow$ & Self-collected & UAVScenes \\
 \midrule
 -- & -- & -- & $31.99\pm0.58$ & 40.34 & 49.37 & 22.57 & 4.79 & 44.03 & 22.96 \\
 \addlinespace[3pt]
 $\checkmark$ & -- & -- & $32.29\pm0.10$ & 40.60 & 50.19 & 23.27 & 5.02 & 44.09 & 23.43 \\
 -- & $\checkmark$ & -- & $32.35\pm0.49$ & 40.64 & 48.57 & 21.91 & 4.64 & 42.68 & 24.61 \\
 -- & -- & $\checkmark$ & $32.30\pm0.99$ & 40.31 & 48.26 & 24.64 & \textbf{4.59} & 44.19 & 23.39 \\
 \addlinespace[3pt]
 -- & $\checkmark$ & $\checkmark$ & $34.15\pm0.51$ & 42.15 & 49.34 & 23.95 & 5.16 & 47.44 & 24.18 \\
 $\checkmark$ & -- & $\checkmark$ & $33.29\pm0.05$ & 41.13 & 48.84 & 26.20 & 4.75 & 45.92 & 23.82 \\
 $\checkmark$ & $\checkmark$ & -- & $33.63\pm0.22$ & 41.67 & 50.09 & 23.78 & 5.29 & 45.65 & \textbf{24.62} \\
 \addlinespace[3pt]
 $\checkmark$ & $\checkmark$ & $\checkmark$ & $\mathbf{39.93\pm0.18}$ & \textbf{46.82} & \textbf{51.12} & \textbf{30.88} & 5.05 & \textbf{61.19} & 23.99 \\
 \bottomrule
 \end{tabular*}
\end{table}

\noindent\textbf{Complementarity of the modules.}
Adding VRC, CLC or CASD alone to the base model raised mIoU by 0.30, 0.36 and 0.31 percentage points, respectively. When the other two modules were already active, the corresponding gains were 5.78, 6.64 and 6.30 percentage points. For each module, the gain was larger in the latter setting for all three seeds.

Relative to the base model, the full model increased mIoU from $31.99\%$ to $39.93\%$ and boundary F1 from $22.57\%$ to $30.88\%$. Six of the seven scenes showed higher mIoU. The mean gain was 17.16 percentage points for the three self-collected scenes and 1.02 percentage points for the four public scenes. Among the 54 scene--query pairs with visible targets, mean IoU increased for 30, decreased for 21 and remained unchanged for 3.

\noindent\textbf{Cross-view disagreement and VRC.}
For each Gaussian, we measured disagreement as the mean of $1-\rho_{iv}$ over fitting views (Eq.~\eqref{eq:loo}) and projected it onto the evaluation images using the rendering contributions as weights. Within each target-visible sample, we split foreground and background pixels separately into high- and low-disagreement groups at their respective medians. Both models used the same groups across 1,417 eligible samples (\ref{app:exp}).

With CLC and CASD active, adding VRC increased recall from $59.63\%$ to $62.61\%$ for foreground pixels with low disagreement and from $47.61\%$ to $53.48\%$ for those with high disagreement. Among background pixels with high disagreement, the fraction misclassified as foreground fell from $9.57\%$ to $7.25\%$. VRC thus reduced both missed detections and false positives in regions of high disagreement.

\noindent\textbf{Scene-specific language calibration across classes.}
With VRC and CASD active, adding CLC raised AP across the seven scenes from $48.84\%$ to $51.12\%$. For buildings at Jiugong Mountain, AP increased from $23.33\%$ to $93.69\%$ and mean IoU from $4.75\%$ to $80.80\%$. For roofs at HK Airport, AP increased from $80.01\%$ to $90.38\%$, yet mean IoU fell from $67.22\%$ to $19.74\%$. Even when foreground pixels rank higher, a fixed threshold can yield masks that poorly match the target extent.

\begin{figure}[!htb]
  \centering
  \includegraphics[width=\linewidth]{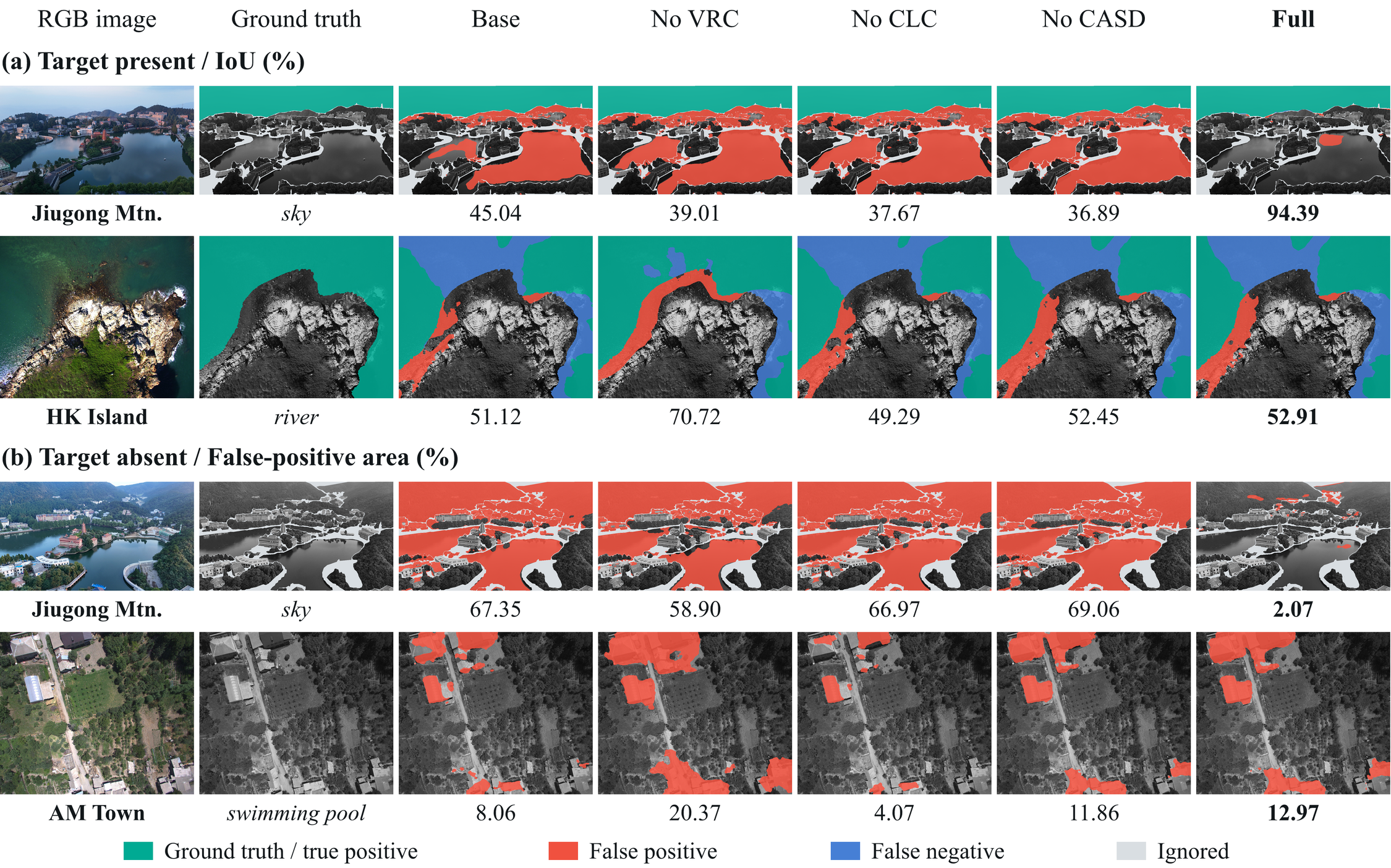}
  \caption{Module ablations (Git-RSCLIP, seed 0). The columns show the image, reference mask, base model, models without VRC, CLC, or CASD, and the full model. (a) Full-image IoU (\%) when the target is visible. The river example has the median IoU of the full model across the 51 views with a visible river. (b) False-positive area as a fraction of valid image area (\%) when the target is absent. Colors follow Fig.~\ref{fig:comp-error}.}
  \label{fig:module-effects}
\end{figure}

In Fig.~\ref{fig:module-effects}, removing any one module causes large areas of the lake at Jiugong Mountain to be classified as sky. In the river example at HK Island, removing VRC recovers some nearshore water but also misclassifies more of the rocky shore as water. Across the 51 views in which the river was visible, mean IoU for this query was $60.26\%$ without VRC and $43.71\%$ with the full model.

\clearpage

\noindent\textbf{Coverage-aware decoding and false positives.}
With VRC and CLC active, adding CASD reduced the fraction of valid image area occupied by false negatives from $4.49\%$ to $2.54\%$ and by false positives from $6.74\%$ to $6.37\%$ for visible targets. We aggregated both fractions in the same way as mIoU. Boundary F1 rose from $23.78\%$ to $30.88\%$. Across the five thresholds in Section~\ref{sec:exp-threshold}, adding CASD improved mIoU by 6.06 to 6.37 percentage points.

Adding CASD reduced Absent FPR from $5.29\%$ to $5.05\%$, still above the base model's $4.79\%$. Table~\ref{tab:app-absence} gives the results by scene. In Fig.~\ref{fig:module-effects}(b), CASD markedly reduces false positives over the lake at Jiugong Mountain, although this is the only target-absent sample in that scene.

\subsection{Sensitivity to the segmentation threshold}
\label{sec:exp-threshold}

For all 305 evaluation views, we kept the continuous response maps and majority filter fixed and varied the segmentation threshold from 0.20 to 0.60 in steps of 0.10. The mIoU comparison includes the four Git-RSCLIP methods in Fig.~\ref{fig:comp-error} and GOI + APE, the strongest baseline in Table~\ref{tab:main-results}.

For visible targets, we also measured the difference between predicted and annotated foreground areas. Let $P$ and $G$ denote the predicted and reference foreground regions within the valid image area $\Omega$. The foreground area error for one sample is
\begin{equation}
 E_{\mathrm{area}}=100\,\frac{\bigl|\,|P|-|G|\,\bigr|}{|\Omega|}.
 \label{eq:exp-area}
\end{equation}
We report this error in percentage points and aggregate it in the same way as mIoU. Regions of similar area can still be disjoint.

\clearpage
\begin{figure}[!ht]
 \centering
 \includegraphics[width=\linewidth]{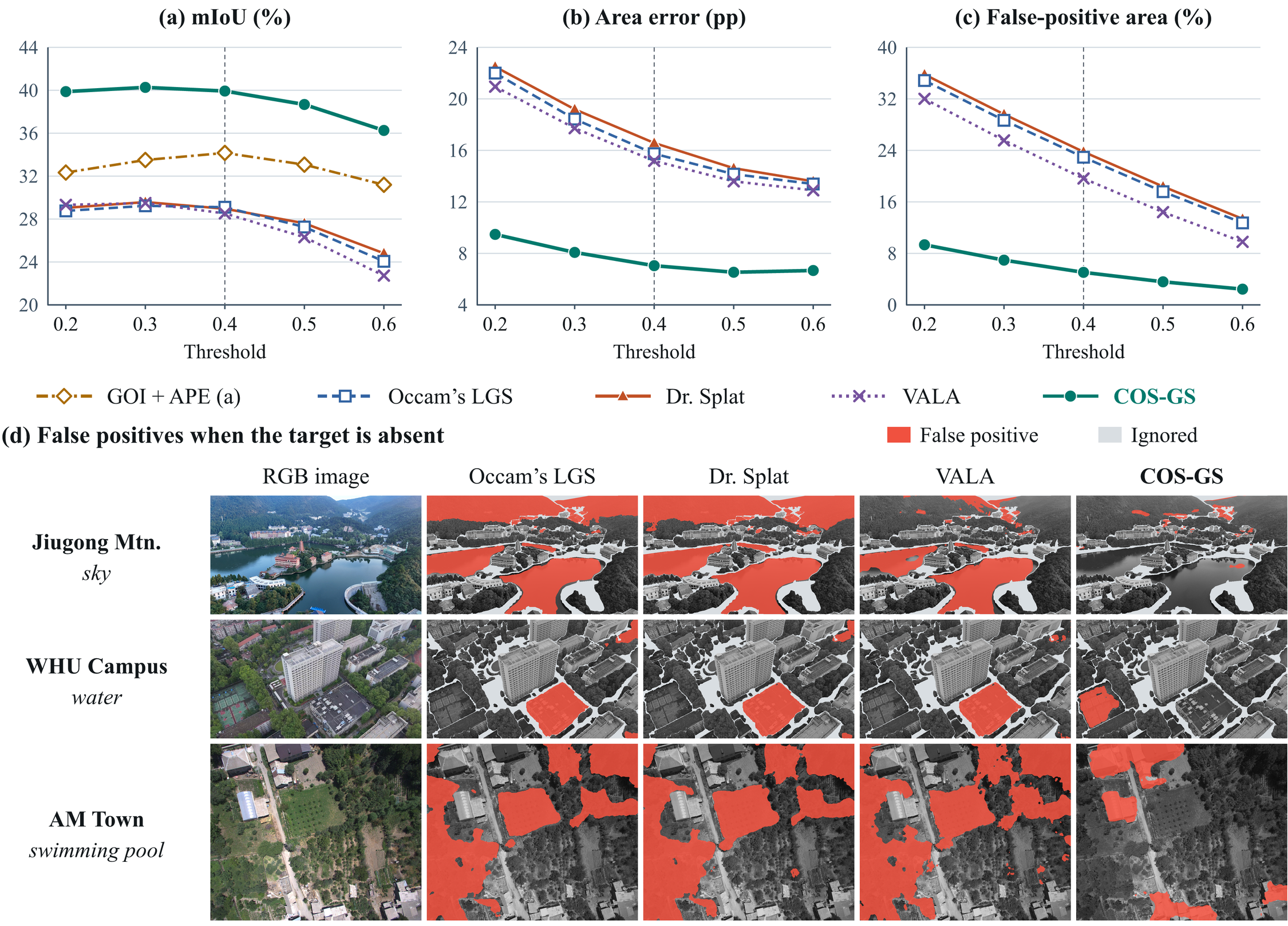}
 \caption{Effects of the segmentation threshold. (a) mIoU for visible targets. (b) Foreground area error in percentage points. (c) Absent FPR. Vertical dashed lines mark the common threshold of 0.40. (d) Predictions at this threshold for three target-absent samples. Vermilion denotes false positives and light gray ignored pixels. GOI + APE appears only in (a). The other four methods use Git-RSCLIP. COS-GS curves show means over three seeds, and the image examples use seed 0.}
 \label{fig:thresholds}
\end{figure}

COS-GS exceeded GOI + APE in mIoU at all five thresholds by 5.06 to 7.54 percentage points (Fig.~\ref{fig:thresholds}(a)). COS-GS peaked at a threshold of 0.30 ($40.27\%$), while GOI + APE peaked at 0.40 ($34.16\%$). At the common threshold of 0.40, COS-GS achieved $39.93\%$ mIoU, 0.34 percentage points below its peak.

Among the four methods using Git-RSCLIP, COS-GS had the lowest foreground area error at all five thresholds. At 0.40, the error was 7.05 percentage points for COS-GS and 15.19 to 16.58 percentage points for the other three methods. Raising the threshold from 0.30 to 0.60 reduced Absent FPR for COS-GS from $6.95\%$ to $2.45\%$, while mIoU for visible targets fell from $40.27\%$ to $36.26\%$.

In Fig.~\ref{fig:thresholds}(d), all three baselines label part of the lake at Jiugong Mountain as sky. False positives cover $24.03\%$ to $47.60\%$ of the valid image area for these methods and $2.07\%$ for COS-GS. For the swimming pool query in AM Town, COS-GS still misclassifies $12.97\%$ of the valid image area as foreground. Fig.~\ref{fig:app-author} further compares the unified pixelwise decoding with the original 3D Gaussian selection strategies of Dr.~Splat and VALA, where stricter 3D selection can lower false positives on absent targets at the cost of reduced IoU when targets are visible.

\clearpage
\subsection{Cross-view and open-vocabulary scene queries}
\label{sec:exp-open}

\begin{figure}[!htbp]
 \centering
 \includegraphics[width=\linewidth]{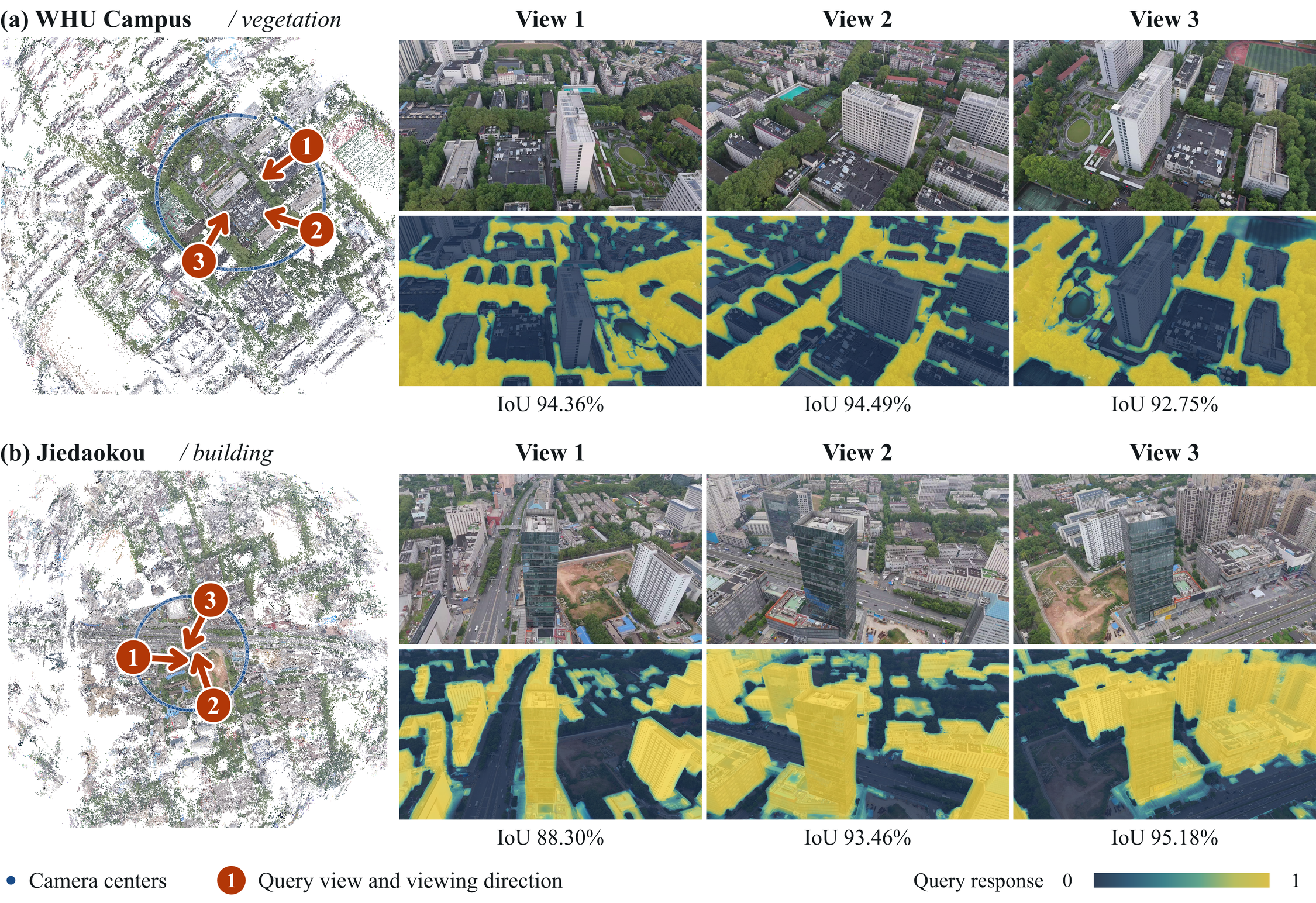}
 \caption{Responses to the same query from different viewpoints (Git-RSCLIP, seed 0). The overhead projection on the left shows Gaussian centers and camera positions. Numbers and arrows mark the positions and viewing directions of the three evaluation cameras shown on the right. For each scene, the upper row shows the images and the lower row the normalized responses.}
 \label{fig:multiview}
\end{figure}

\noindent\textbf{Changing the viewpoint.}
COS-GS computes foreground scores for the Gaussians only once per query. Fig.~\ref{fig:multiview} shows responses for vegetation at WHU Campus and buildings in Jiedaokou across three evaluation views each. The position and visible extent of vegetation along campus roads change with camera motion, yet vegetation IoU exceeds $92\%$ in all three views. In Jiedaokou, the response covers the roofs and facades of high-rise buildings as their front and side elevations come into view.

\clearpage
\begin{figure}[!ht]
 \centering
 \includegraphics[width=\linewidth]{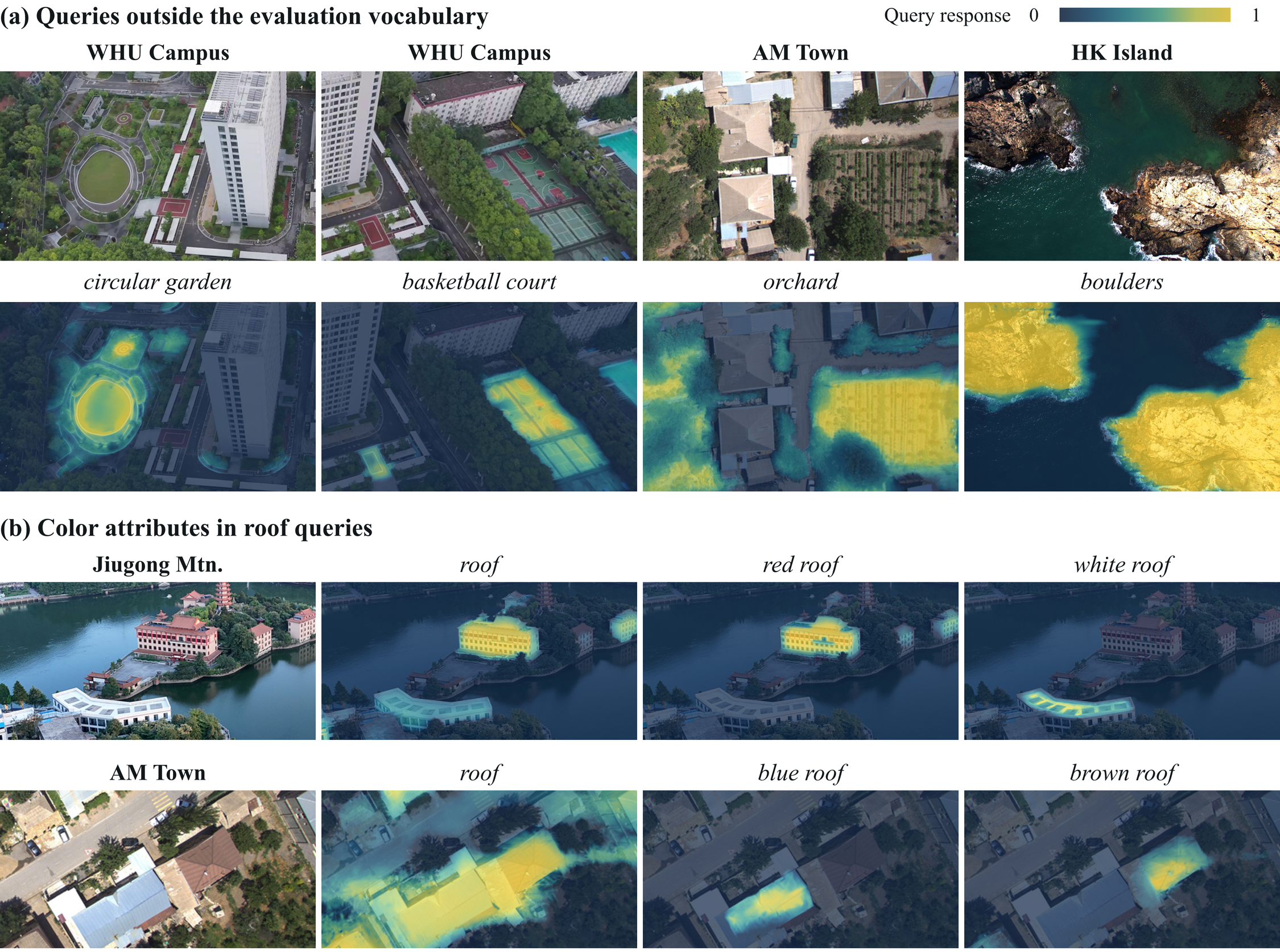}
 \caption{Open-vocabulary queries (Git-RSCLIP, seed 0). (a) Objects outside the evaluation vocabulary of the seven scenes. (b) Different color attributes applied to the same noun. Each heatmap is normalized separately for each view and query, with yellow denoting relatively high responses.}
 \label{fig:open-query}
\end{figure}

\noindent\textbf{Queries outside the evaluation vocabulary.}
We queried the scene with new descriptions while keeping the geometry, codebook and sparse assignments fixed. In Fig.~\ref{fig:open-query}(a), ``circular garden'' and ``basketball court'' elicit localized responses over the corresponding campus features. In AM Town, the response to ``orchard'' concentrates on rows of plantings and extends into surrounding vegetation. At HK Island, ``boulders'' highlights exposed rocks along the shore. These examples are qualitative because pixel annotations are unavailable for these objects.

\noindent\textbf{Specifying attributes.}
In one image of Jiugong Mountain, ``roof'' activates both nearby and distant roofs. Adding a color shifts the strongest responses to distant buildings with red roofs for ``red roof'' and to nearby white roofs for ``white roof''. Adjacent blue and brown roofs in AM Town show a similar pattern (Fig.~\ref{fig:open-query}(b)). Although color changes the spatial focus of the response, some responses still extend from the roof onto the facade of the same building.

\clearpage
\subsection{Effects of query wording and text templates}
\label{sec:exp-templates}

\noindent\textbf{Alternative descriptions of the same target.}
We selected one class in each of five scenes and queried it by its annotated class name, by the name with scene context and by a more detailed phrase describing its appearance or components. For Jiedaokou, the queries were ``building'', ``building in an urban district'' and ``building in an urban district, including its visible roof and facades''.

For each seed, we fixed the model and background reference terms and changed only the query text. All three formulations used the same views and annotations, covering 127 target-visible samples across the five queries. Adding scene context increased the mean predicted area and recall for all five queries, but mean IoU improved for only two (Table~\ref{tab:app-text-levels}).

\begin{figure}[!htbp]
 \centering
 \includegraphics[width=\linewidth]{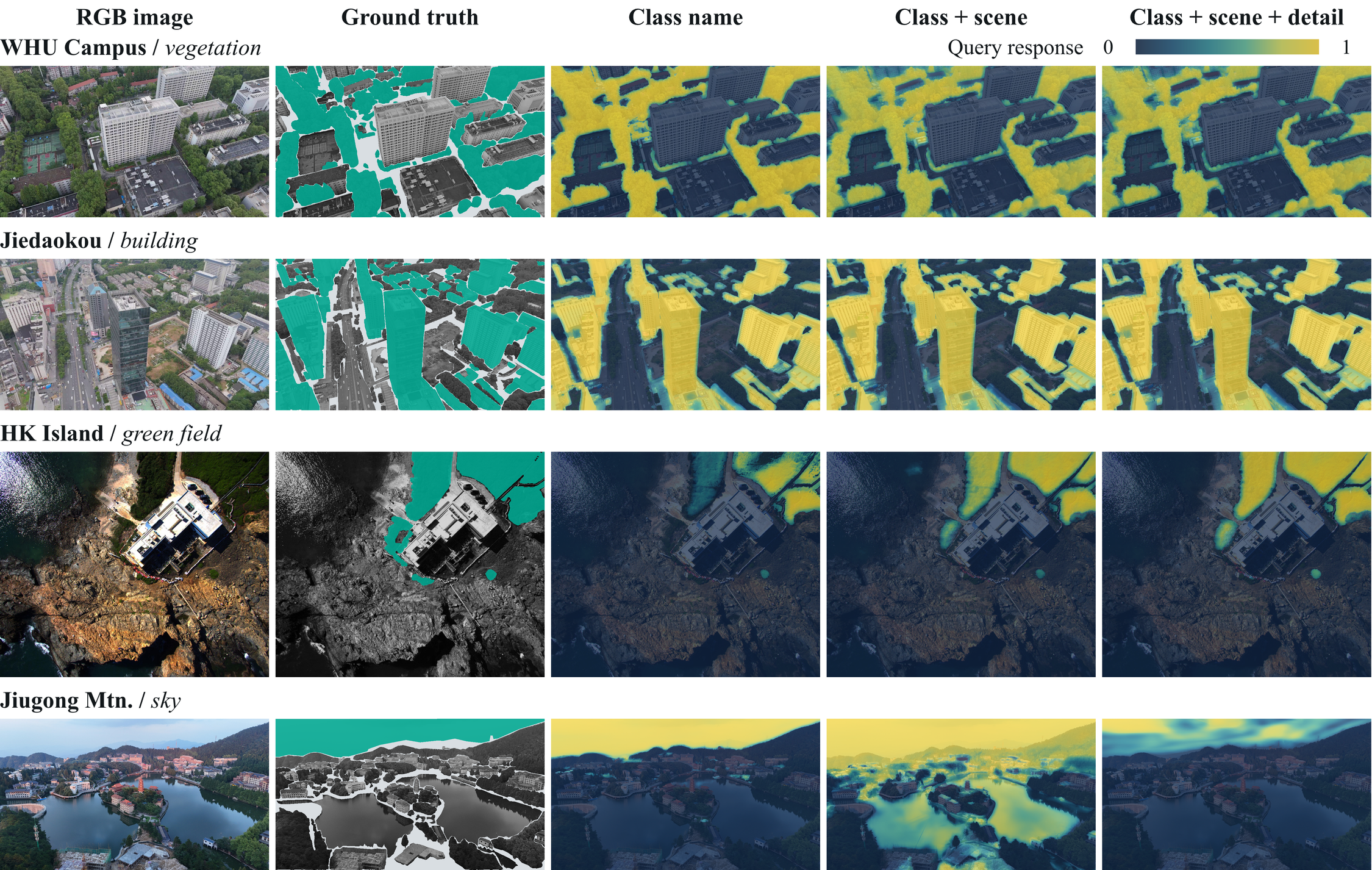}
 \caption{Responses to alternative descriptions of the same target (Git-RSCLIP, seed 0). Columns show the image, the reference mask, and responses to the class name alone, the class name with scene context, and the query with additional object details. In the masks, teal marks the target and light gray marks ignored pixels. Each response map is normalized independently, with yellow indicating a relatively high response.}
 \label{fig:query-text}
\end{figure}

Fig.~\ref{fig:query-text} illustrates how a larger predicted area can affect segmentation. At HK Island, the class name alone missed much of the green field. Adding the island setting raised recall from $48.44\%$ to $73.77\%$ and mean IoU from $48.29\%$ to $59.15\%$. Describing the pattern of vegetation cover increased mean IoU further to $72.67\%$.

At Jiugong Mountain, the sky occupied $20.97\%$ of the valid image area on average. The class name alone yielded a predicted area of $21.48\%$. Adding the mountain setting extended the response over the lake and shoreline. The predicted area rose to $65.32\%$, and mean IoU fell from $88.80\%$ to $31.74\%$. Specifying clear sky and clouds above the ridges brought mean IoU back to $71.32\%$.

\clearpage
\noindent\textbf{Changing query templates with the model fixed.}
We also applied the same image descriptions to all classes. We encoded the raw query and three variants referring to aerial, satellite and drone imagery, then averaged the four unit vectors and normalized the result (\ref{app:route}). The six 3D methods in this comparison used the same two sets of Git-RSCLIP query embeddings. For each method, we changed only the target query embedding, keeping the 3D model and background reference terms fixed.

\begin{table}[!ht]
 \centering
 \caption{Effect of query templates with fixed 3D models (Git-RSCLIP, \%). For each of the first five methods, we used a single model per scene (seed 0 for LangSplatV2, Occam's~LGS, and GOI) for the paired comparison. For COS-GS, we report the mean over three seeds with the four-template ensemble used in training. Raw and Four denote raw text and the four-template ensemble. $\Delta$ is the change in seven-scene mIoU from Raw to Four in percentage points, computed before rounding.}
 \label{tab:query-templates}
 \small
 \setlength{\tabcolsep}{2.4pt}
 \renewcommand{\arraystretch}{1.08}
 \begin{tabular*}{\linewidth}{@{\extracolsep{\fill}}lrrrrrrrrr@{}}
 \toprule
 \multirow{2}{*}{Method} & \multicolumn{3}{c}{Overall mIoU $\uparrow$} & \multicolumn{2}{c}{Self-collected mIoU $\uparrow$} & \multicolumn{2}{c}{UAVScenes mIoU $\uparrow$} & \multicolumn{2}{c}{Absent FPR $\downarrow$} \\
 \cmidrule(lr){2-4}\cmidrule(lr){5-6}\cmidrule(lr){7-8}\cmidrule(l){9-10}
 & Raw & Four & $\Delta$ & Raw & Four & Raw & Four & Raw & Four \\
 \midrule
 LangSplatV2 & 29.00 & 30.03 & $+1.03$ & 43.99 & 45.92 & 17.76 & 18.12 & 18.05 & 13.85 \\
 Occam's~LGS & 29.10 & 29.74 & $+0.64$ & 43.41 & 43.50 & 18.37 & 19.43 & 22.93 & 18.97 \\
 Dr.~Splat & 28.96 & 30.03 & $+1.07$ & 42.84 & 43.81 & 18.55 & 19.69 & 23.78 & 19.21 \\
 VALA & 28.53 & 29.58 & $+1.06$ & 42.69 & 43.88 & 17.90 & 18.86 & 19.63 & 15.72 \\
 GOI & 29.22 & 30.70 & $+1.48$ & 44.99 & 46.36 & 17.40 & 18.96 & 25.99 & 21.28 \\
 \midrule
 COS-GS & 36.86 & 42.22 & $+5.36$ & 55.81 & 60.43 & 22.65 & 28.56 & 6.34 & 4.29 \\
 \bottomrule
 \end{tabular*}
\end{table}

For the five baselines, the four-template ensemble increased mIoU across the seven scenes by 0.64 to 1.48 percentage points and reduced Absent FPR by 3.92 to 4.72 percentage points (Table~\ref{tab:query-templates}). Boundary F1 improved for all five methods (Table~\ref{tab:app-template-metrics}). Their mIoU increased in Jiedaokou and decreased at Jiugong Mountain (Table~\ref{tab:app-template-scenes}). For COS-GS trained with the four-template ensemble, switching from raw queries to the ensemble increased mIoU from $36.86\%$ to $42.22\%$.

\noindent\textbf{Matching the text settings for training and querying.}
COS-GS also uses text to generate training supervision. We therefore trained separate models from scratch with raw text and with the four-template ensemble, using the corresponding text setting at query time.

\begin{table}[!ht]
 \centering
 \caption{COS-GS with different text settings for training and querying (\%). The training setting applies to both training descriptions and background reference terms. Raw and Four denote raw text and the four-template ensemble. Results are means over three seeds, with the sample standard deviation also reported for mIoU. Bold indicates the best result for each encoder.}
 \label{tab:templates}
 \small
 \setlength{\tabcolsep}{2.5pt}
 \renewcommand{\arraystretch}{1.05}
 \begin{tabular*}{\linewidth}{@{\extracolsep{\fill}}lllccccccc@{}}
 \toprule
 \multirow{2}{*}{Encoder} & \multicolumn{2}{c}{Text setting} & \multicolumn{4}{c}{Target visible} & Target absent & \multicolumn{2}{c}{mIoU by dataset $\uparrow$} \\
 \cmidrule(lr){2-3}\cmidrule(lr){4-7}\cmidrule(lr){8-8}\cmidrule(l){9-10}
 & Training & Query & mIoU $\uparrow$ & F1 $\uparrow$ & AP $\uparrow$ & Boundary F1 $\uparrow$ & Absent FPR $\downarrow$ & Self-collected & UAVScenes \\
 \midrule
 \multirow{3}{*}{Git-RSCLIP} & Raw & Raw & $39.93\pm0.18$ & 46.82 & 51.12 & 30.88 & 5.05 & \textbf{61.19} & 23.99 \\
  & Four & Raw & $36.86\pm0.49$ & 43.78 & 49.10 & 28.63 & 6.34 & 55.81 & 22.65 \\
  & Four & Four & $\mathbf{42.22\pm0.45}$ & \textbf{49.34} & \textbf{52.78} & \textbf{32.34} & \textbf{4.29} & 60.43 & \textbf{28.56} \\
 \midrule
 \multirow{2}{*}{OpenCLIP} & Raw & Raw & $\mathbf{32.28\pm0.65}$ & \textbf{38.39} & 44.19 & \textbf{26.86} & 10.90 & 50.80 & \textbf{18.38} \\
  & Four & Four & $29.89\pm0.14$ & 36.18 & \textbf{44.63} & 25.77 & \textbf{5.51} & \textbf{58.10} & 8.74 \\
 \bottomrule
 \end{tabular*}
\end{table}

With Git-RSCLIP, using the four-template ensemble for both training and querying increased overall mIoU from $39.93\%$ to $42.22\%$ (Table~\ref{tab:templates}). The gain came primarily from UAVScenes, where mIoU rose by 4.57 percentage points. It fell by 0.75 percentage points on the self-collected scenes. OpenCLIP showed the opposite pattern, with a gain of 7.30 percentage points on the self-collected scenes and a drop of 9.64 percentage points on UAVScenes.

\clearpage
\subsection{Computational and storage costs}
\label{sec:exp-cost}

On a single NVIDIA RTX 4090, joint training for 1,120 steps with precomputed geometry and semantic observations took $(89.75\pm0.51)$~s. After training, fusing observations and decoding all queries took an average of 10.15~s per scene (Table~\ref{tab:exp-cost}).

\begin{table}[!htb]
 \centering
 \caption{Image resolution for geometry optimization and semantic rendering, storage (MiB) and runtime (s) of the main model. Times are means over three seeds and include initialization, data input and output, and computation for all queries and evaluation views.}
 \label{tab:exp-cost}
 \small
 \setlength{\tabcolsep}{3pt}
 \renewcommand{\arraystretch}{1.05}
 \begin{tabular*}{\linewidth}{@{\extracolsep{\fill}}llrrrrrr@{}}
 \toprule
 \multirow{2}{*}{Scene} & \multirow{2}{*}{Resolution} & \multirow{2}{*}{Gaussians} & \multirow{2}{*}{Queries} & \multicolumn{2}{c}{Storage (MiB)} & \multicolumn{2}{c}{Time (s)} \\
 \cmidrule(lr){5-6}\cmidrule(l){7-8}
 & & & & Sparse field & Query scores & Fusion + decoding & Rendering + evaluation \\
 \midrule
 WHU Campus & $960\times540$ & 1,726,254 & 4 & 41.60 & 13.17 & 12.86 & 4.05 \\
 Jiugong Mountain & $1008\times567$ & 841,416 & 4 & 20.50 & 6.42 & 6.88 & 3.30 \\
 Jiedaokou & $960\times540$ & 2,815,713 & 6 & 67.57 & 32.22 & 12.00 & 4.70 \\
 AM Town & $612\times512$ & 2,995,635 & 18 & 71.86 & 102.85 & 9.67 & 5.97 \\
 AM Valley & $612\times512$ & 2,997,976 & 18 & 71.92 & 102.93 & 9.48 & 5.52 \\
 HK Airport & $612\times512$ & 2,997,461 & 18 & 71.90 & 102.91 & 10.10 & 5.80 \\
 HK Island & $612\times512$ & 2,995,704 & 18 & 71.86 & 102.85 & 10.04 & 5.15 \\
 \bottomrule
 \end{tabular*}
\end{table}

For each Gaussian, the sparse assignments require 4 indices of 8 bits each and 4 weights of 32 bits each, totaling 20 bytes. Storing a 1,024-dimensional half-precision feature directly would require 2,048 bytes. The sparse representation occupies 417.21~MiB across all seven scenes, including the codebooks, validity flags and auxiliary quantities. Half-precision foreground scores, which can be reused across views, occupy another 463.35~MiB. Neither figure includes geometry, network weights or cached visual features.

\section{Discussion}
\label{sec:discussion}

\subsection{The role of sparse assignments in cross-view queries}
\label{sec:discussion-assignment}

In Table~\ref{tab:ablation}, each module yields a larger gain in mIoU when both other modules are active. All three operate on the same sparse assignments. Changing the observation weights in VRC can alter both the codewords selected for each Gaussian and the weights they receive. These assignments determine which Gaussians contribute appearance cues to each codeword in CLC and which candidate codewords CASD can reweight for a given query.

This interaction is most pronounced at Jiugong Mountain. With the other two modules active, adding VRC, CLC, or CASD increases mIoU by 28.36, 34.45, or 27.86 percentage points, respectively (Table~\ref{tab:app-scene-effects}). In Fig.~\ref{fig:module-effects}, the full model distinguishes the lake from the sky despite their similar colors. At HK Island, however, adding VRC causes the model to miss some nearshore water. Reflections and shadows can change the appearance of the water. Disagreement across views may therefore reflect genuine variation within an object as well as segmentation errors.

The effect of coverage calibration also varies across scenes. With VRC and CLC active, adding CASD reduces mIoU by 1.76 percentage points at HK Airport and 2.80 points at HK Island. When objects of the same class vary widely in scale, a decision boundary estimated from the response distribution of the entire scene may be poorly suited to individual object boundaries.

\subsection{Object scale and differences across scenes}
\label{sec:discussion-scale}

For a given boundary displacement, the relative area error generally increases with the perimeter-to-area ratio. Narrow roads, scattered vehicles, and rows of solar panels are particularly sensitive to such errors. In Fig.~\ref{fig:small-targets}, COS-GS locates some sedans but merges adjacent vehicles with the road. Across the 29 views of HK Airport in which sedans are visible, their mean IoU is only $11.59\%$.

Class granularity also affects scene averages. The three self-collected scenes each have 4 to 6 query classes, and building annotations include both roofs and facades. The four public scenes share a vocabulary of 18 query classes, with separate labels for roofs, several road types, and small facilities. Each class visible in at least one evaluation view contributes equally to the scene average. Errors on small objects thus contribute to differences in accuracy across scenes.

\subsection{Text descriptions and target extent}
\label{sec:discussion-text}

Specifying a color in a query for ``roof'' changes which buildings the query selects (Fig.~\ref{fig:open-query}). Adding a mountain setting to a query for ``sky'' should still select the same expanse of sky (Fig.~\ref{fig:query-text}). The first task requires sensitivity to attributes, while the second requires a stable estimate of target extent as the wording changes.

In these five examples, adding scene context expanded the predicted foreground. The effect on segmentation depended on how much of the additional area belonged to the target. The green field query recovered previously missed vegetation at HK Island, whereas the sky query included large parts of the lake at Jiugong Mountain.

Text templates also change the supervision used to train COS-GS. At HK Airport, switching to the four-template ensemble for training while retaining the raw query text increases mean IoU for roofs from $19.74\%$ to $74.23\%$. When the same model also uses the ensemble at query time, mean IoU for roofs falls slightly to $73.68\%$, whereas mean IoU for sedans rises from $2.38\%$ to $25.74\%$ (Table~\ref{tab:app-template-cases}). The sensitivity to training descriptions and query wording thus varies across object classes.

\subsection{Scope and limitations}
\label{sec:limits}

Camera pose errors, incomplete surface reconstruction, and 2D segmentation errors all affect the semantic observations associated with each Gaussian. If the same boundary error recurs across views, the rendering supervision may inherit that error.

When the target is absent, false positives cover $5.05\%$ of valid pixels on average. Of the 3,124 target-absent view--query pairs, only 20, 16, and 16 yield no predicted foreground pixels in the valid region for the three seeds, respectively. Normalizing each view independently can amplify differences in background responses, pushing some pixels above the threshold. Decisions about target presence could also account for responses before normalization and for target visibility.

We evaluate semantic queries on held-out views of reconstructed survey areas. All images contribute to geometric reconstruction, and most evaluation views have viewing directions close to those of nearby fitting views. We also consulted this benchmark during model selection. Applying COS-GS to a new survey area requires reconstructing its geometry and fitting its semantic field. Generalization across regions, seasons, and sensors remains to be assessed independently.

\section{Conclusion}
\label{sec:conclusion}

We presented COS-GS for open-vocabulary 3D scene understanding from UAV imagery. Sparse assignments of Gaussians to scene codewords link cross-view fusion, language calibration, and semantic decoding. COS-GS uses codeword co-occurrence and local appearance to calibrate text matching, then estimates target extent from the 3D response distribution and projected coverage across views. Once the semantic field has been fitted, users can change the query without retraining the model.

Across seven UAV scenes, COS-GS with Git-RSCLIP and raw text achieves an mIoU of $(39.93\pm0.18)\%$, exceeding GOI + APE by 5.77 percentage points. Enabling all three modules increases mIoU and boundary F1 by 7.94 and 8.31 percentage points, respectively, over the base model. In regions with substantial disagreement across views, adding VRC reduces both false negatives and false positives.

When the target is absent, false positives cover $5.05\%$ of valid pixels on average, and most images still contain some false detections. Future work could use visibility cues to determine whether the target is present and local boundary information to separate densely clustered small objects.

\section*{Acknowledgments}
This work was supported by the National Natural Science Foundation of China (42422109 and 42371366) and the Key Laboratory of Spatial-temporal Big Data Analysis and Application of Natural Resources in Megacities, Ministry of Natural Resources (KFKT-2024-05). We thank the research teams that made their data and code publicly available.

\setlength{\bibsep}{5pt plus 1pt minus 1pt}
\bibliography{references}

@article{alami2026aerial,
  author = {Alami, Ashkan and Remondino, Fabio},
  title = {Open-Vocabulary Segmentation of Aerial Point Clouds},
  journal = {Remote Sensing},
  volume = {18},
  number = {4},
  pages = {572},
  year = {2026},
  doi = {10.3390/rs18040572}
}

@inproceedings{alegret2026gala,
  author = {Alegret, Elena and Li, Kunyi and Wang, Sen and Liang, Siyun and Niemeyer, Michael and Gasperini, Stefano and Navab, Nassir and Tombari, Federico},
  title = {{GALA}: Guided Attention with Language Alignment for Open Vocabulary {Gaussian} Splatting},
  booktitle = {2026 International Conference on {3D} Vision ({3DV})},
  pages = {1717--1727},
  year = {2026},
  doi = {10.1109/3DV69130.2026.00163}
}

@inproceedings{cheng2025occam,
  author = {Cheng, Jiahuan and Zaech, Jan-Nico and Van Gool, Luc and Paudel, Danda Pani},
  title = {{Occam's LGS}: An Efficient Approach for Language {Gaussian} Splatting},
  booktitle = {36th British Machine Vision Conference ({BMVC})},
  publisher = {BMVA},
  year = {2025},
  url = {https://bmva-archive.org.uk/bmvc/2025/assets/papers/Paper_694/paper.pdf}
}

@inproceedings{cherti2023openclip,
  author = {Cherti, Mehdi and Beaumont, Romain and Wightman, Ross and Wortsman, Mitchell and Ilharco, Gabriel and Gordon, Cade and Schuhmann, Christoph and Schmidt, Ludwig and Jitsev, Jenia},
  title = {Reproducible Scaling Laws for Contrastive Language-Image Learning},
  booktitle = {Proceedings of the IEEE/CVF Conference on Computer Vision and Pattern Recognition},
  pages = {2818--2829},
  year = {2023},
  doi = {10.1109/CVPR52729.2023.00276}
}

@article{deng2025depth,
  author = {Deng, Wei and Li, Huifang and Shen, Huanfeng},
  title = {Depth-Enhanced Neural Radiance Fields for {UAV}-Based {3-D} Reconstruction via Bidirectional Optimization and Space Warping},
  journal = {IEEE Transactions on Geoscience and Remote Sensing},
  volume = {63},
  pages = {1--14},
  year = {2025},
  doi = {10.1109/TGRS.2025.3626844}
}

@inproceedings{ding2026zerosplat,
  author = {Ding, Jiayu and Song, Meilu and Zhang, Xiaoyi and Jin, Hongbo and Jin, Yichen and Si, Xiangtian},
  title = {{ZeroSplat}: Generalized Referring Segmentation in {3D} {Gaussian} Splatting},
  booktitle = {Computer Vision -- ECCV 2026},
  series = {Lecture Notes in Computer Science},
  volume = {17078},
  publisher = {Springer},
  address = {Cham},
  pages = {147--163},
  year = {2026},
  doi = {10.1007/978-3-032-37393-9_10}
}

@inproceedings{huang2025score,
  author = {Huang, Shiqi and He, Shuting and Qin, Huaiyuan and Wen, Bihan},
  title = {{SCORE}: Scene Context Matters in Open-Vocabulary Remote Sensing Instance Segmentation},
  booktitle = {Proceedings of the IEEE/CVF International Conference on Computer Vision},
  pages = {12559--12569},
  year = {2025},
  doi = {10.1109/ICCV51701.2025.01167}
}

@article{huang2026kgovrseg,
  author = {Huang, Wubiao and Li, Huchen and Zhang, Shuai and Deng, Fei},
  title = {Reducing Semantic Ambiguity in Open-Vocabulary Remote Sensing Image Segmentation via Knowledge Graph-Enhanced Class Representations},
  journal = {ISPRS Journal of Photogrammetry and Remote Sensing},
  volume = {231},
  pages = {837--853},
  year = {2026},
  doi = {10.1016/j.isprsjprs.2025.11.029}
}

@inproceedings{jatavallabhula2023conceptfusion,
  author = {Jatavallabhula, Krishna Murthy and Kuwajerwala, Alihusein and Gu, Qiao and Omama, Mohd and Iyer, Ganesh and Saryazdi, Soroush and Chen, Tao and Maalouf, Alaa and Li, Shuang and Keetha, Nikhil Varma and Tewari, Ayush and Tenenbaum, Joshua and de Melo, Celso and Krishna, Madhava and Paull, Liam and Shkurti, Florian and Torralba, Antonio},
  title = {{ConceptFusion}: Open-Set Multimodal {3D} Mapping},
  booktitle = {Proceedings of Robotics: Science and Systems},
  address = {Daegu, Republic of Korea},
  year = {2023},
  doi = {10.15607/RSS.2023.XIX.066}
}

@article{kerbl2023gaussians,
  author = {Kerbl, Bernhard and Kopanas, Georgios and Leimk{\"u}hler, Thomas and Drettakis, George},
  title = {{3D} {Gaussian} Splatting for Real-Time Radiance Field Rendering},
  journal = {ACM Transactions on Graphics},
  volume = {42},
  number = {4},
  pages = {139:1--139:14},
  year = {2023},
  doi = {10.1145/3592433}
}

@inproceedings{kerr2023lerf,
  author = {Kerr, Justin and Kim, Chung Min and Goldberg, Ken and Kanazawa, Angjoo and Tancik, Matthew},
  title = {{LERF}: Language Embedded Radiance Fields},
  booktitle = {Proceedings of the IEEE/CVF International Conference on Computer Vision},
  pages = {19672--19682},
  year = {2023},
  doi = {10.1109/ICCV51070.2023.01807}
}

@inproceedings{kim2025drsplat,
  author = {Kim, Jun-Seong and Kim, GeonU and Kim, Yu-Ji and Wang, Yu-Chiang Frank and Choe, Jaesung and Oh, Tae-Hyun},
  title = {{Dr. Splat}: Directly Referring {3D} {Gaussian} Splatting via Direct Language Embedding Registration},
  booktitle = {Proceedings of the IEEE/CVF Conference on Computer Vision and Pattern Recognition},
  pages = {14137--14146},
  year = {2025},
  doi = {10.1109/CVPR52734.2025.01319}
}

@inproceedings{kirillov2023sam,
  author = {Kirillov, Alexander and Mintun, Eric and Ravi, Nikhila and Mao, Hanzi and Rolland, Chloe and Gustafson, Laura and Xiao, Tete and Whitehead, Spencer and Berg, Alexander C. and Lo, Wan-Yen and Doll{\'a}r, Piotr and Girshick, Ross},
  title = {Segment Anything},
  booktitle = {Proceedings of the IEEE/CVF International Conference on Computer Vision},
  pages = {3992--4003},
  year = {2023},
  doi = {10.1109/ICCV51070.2023.00371}
}

@inproceedings{kobayashi2022distillation,
  author = {Kobayashi, Sosuke and Matsumoto, Eiichi and Sitzmann, Vincent},
  title = {Decomposing {NeRF} for Editing via Feature Field Distillation},
  booktitle = {Advances in Neural Information Processing Systems 35},
  pages = {23311--23330},
  year = {2022},
  doi = {10.52202/068431-1694}
}

@inproceedings{li2022lseg,
  author = {Li, Boyi and Weinberger, Kilian Q. and Belongie, Serge and Koltun, Vladlen and Ranftl, Ren{\'e}},
  title = {Language-Driven Semantic Segmentation},
  booktitle = {International Conference on Learning Representations},
  year = {2022},
  url = {https://openreview.net/forum?id=RriDjddCLN}
}

@inproceedings{li2025langsplatv2,
  author = {Li, Wanhua and Zhao, Yujie and Qin, Minghan and Liu, Yang and Cai, Yuanhao and Gan, Chuang and Pfister, Hanspeter},
  title = {{LangSplatV2}: High-dimensional {3D} Language {Gaussian} Splatting with {450+ FPS}},
  booktitle = {Advances in Neural Information Processing Systems 38},
  pages = {193100--193124},
  year = {2025},
  doi = {10.52202/085713-5798}
}

@inproceedings{li2025segearthov,
  author = {Li, Kaiyu and Liu, Ruixun and Cao, Xiangyong and Bai, Xueru and Zhou, Feng and Meng, Deyu and Wang, Zhi},
  title = {{SegEarth-OV}: Towards Training-Free Open-Vocabulary Segmentation for Remote Sensing Images},
  booktitle = {Proceedings of the IEEE/CVF Conference on Computer Vision and Pattern Recognition},
  pages = {10545--10556},
  year = {2025},
  doi = {10.1109/CVPR52734.2025.00986}
}

@article{liu2024remoteclip,
  author = {Liu, Fan and Chen, Delong and Guan, Zhangqingyun and Zhou, Xiaocong and Zhu, Jiale and Ye, Qiaolin and Fu, Liyong and Zhou, Jun},
  title = {{RemoteCLIP}: A Vision Language Foundation Model for Remote Sensing},
  journal = {IEEE Transactions on Geoscience and Remote Sensing},
  volume = {62},
  pages = {1--16},
  year = {2024},
  doi = {10.1109/TGRS.2024.3390838}
}

@article{liu2025text2earth,
  author = {Liu, Chenyang and Chen, Keyan and Zhao, Rui and Zou, Zhengxia and Shi, Zhenwei},
  title = {{Text2Earth}: Unlocking Text-Driven Remote Sensing Image Generation with a Global-Scale Dataset and a Foundation Model},
  journal = {IEEE Geoscience and Remote Sensing Magazine},
  volume = {13},
  number = {3},
  pages = {238--259},
  year = {2025},
  doi = {10.1109/MGRS.2025.3560455}
}

@inproceedings{mildenhall2020nerf,
  author = {Mildenhall, Ben and Srinivasan, Pratul P. and Tancik, Matthew and Barron, Jonathan T. and Ramamoorthi, Ravi and Ng, Ren},
  title = {{NeRF}: Representing Scenes as Neural Radiance Fields for View Synthesis},
  booktitle = {Computer Vision -- ECCV 2020},
  series = {Lecture Notes in Computer Science},
  volume = {12346},
  publisher = {Springer},
  address = {Cham},
  pages = {405--421},
  year = {2020},
  doi = {10.1007/978-3-030-58452-8_24}
}

@article{oquab2024dinov2,
  author = {Oquab, Maxime and Darcet, Timoth{\'e}e and Moutakanni, Th{\'e}o and Vo, Huy V. and Szafraniec, Marc and Khalidov, Vasil and Fernandez, Pierre and Haziza, Daniel and Massa, Francisco and El-Nouby, Alaaeldin and Assran, Mahmoud and Ballas, Nicolas and Galuba, Wojciech and Howes, Russell and Huang, Po-Yao and Li, Shang-Wen and Misra, Ishan and Rabbat, Michael and Sharma, Vasu and Synnaeve, Gabriel and Xu, Hu and J{\'e}gou, Herv{\'e} and Mairal, Julien and Labatut, Patrick and Joulin, Armand and Bojanowski, Piotr},
  title = {{DINOv2}: Learning Robust Visual Features without Supervision},
  journal = {Transactions on Machine Learning Research},
  year = {2024},
  url = {https://openreview.net/forum?id=a68SUt6zFt}
}

@article{peng2026gags,
  author = {Peng, Yuning and Wang, Haiping and Liu, Yuan and Wen, Chenglu and Dong, Zhen and Yang, Bisheng},
  title = {{GAGS}: Granularity-Aware Feature Distillation for Language {Gaussian} Splatting},
  journal = {Proceedings of the AAAI Conference on Artificial Intelligence},
  volume = {40},
  number = {10},
  pages = {8376--8384},
  year = {2026},
  doi = {10.1609/aaai.v40i10.37787}
}

@inproceedings{qin2024langsplat,
  author = {Qin, Minghan and Li, Wanhua and Zhou, Jiawei and Wang, Haoqian and Pfister, Hanspeter},
  title = {{LangSplat}: {3D} Language {Gaussian} Splatting},
  booktitle = {Proceedings of the IEEE/CVF Conference on Computer Vision and Pattern Recognition},
  pages = {20051--20060},
  year = {2024},
  doi = {10.1109/CVPR52733.2024.01895}
}

@inproceedings{qu2024goi,
  author = {Qu, Yansong and Dai, Shaohui and Li, Xinyang and Lin, Jianghang and Cao, Liujuan and Zhang, Shengchuan and Ji, Rongrong},
  title = {{GOI}: Find {3D} {Gaussians} of Interest with an Optimizable Open-Vocabulary Semantic-Space Hyperplane},
  booktitle = {Proceedings of the 32nd ACM International Conference on Multimedia},
  pages = {5328--5337},
  year = {2024},
  doi = {10.1145/3664647.3680852}
}

@inproceedings{radford2021clip,
  author = {Radford, Alec and Kim, Jong Wook and Hallacy, Chris and Ramesh, Aditya and Goh, Gabriel and Agarwal, Sandhini and Sastry, Girish and Askell, Amanda and Mishkin, Pamela and Clark, Jack and Krueger, Gretchen and Sutskever, Ilya},
  title = {Learning Transferable Visual Models From Natural Language Supervision},
  booktitle = {Proceedings of the 38th International Conference on Machine Learning},
  series = {Proceedings of Machine Learning Research},
  volume = {139},
  pages = {8748--8763},
  publisher = {PMLR},
  year = {2021},
  url = {https://proceedings.mlr.press/v139/radford21a.html}
}

@inproceedings{shen2024ape,
  author = {Shen, Yunhang and Fu, Chaoyou and Chen, Peixian and Zhang, Mengdan and Li, Ke and Sun, Xing and Wu, Yunsheng and Lin, Shaohui and Ji, Rongrong},
  title = {Aligning and Prompting Everything All at Once for Universal Visual Perception},
  booktitle = {Proceedings of the IEEE/CVF Conference on Computer Vision and Pattern Recognition},
  pages = {13193--13203},
  year = {2024},
  doi = {10.1109/CVPR52733.2024.01253}
}

@inproceedings{shi2024legaussians,
  author = {Shi, Jin-Chuan and Wang, Miao and Duan, Hao-Bin and Guan, Shao-Hua},
  title = {Language Embedded {3D} {Gaussians} for Open-Vocabulary Scene Understanding},
  booktitle = {Proceedings of the IEEE/CVF Conference on Computer Vision and Pattern Recognition},
  pages = {5333--5343},
  year = {2024},
  doi = {10.1109/CVPR52733.2024.00510}
}

@article{sinha2025spectralgaussians,
  author = {Sinha, Saptarshi Neil and Graf, Holger and Weinmann, Michael},
  title = {{SpectralGaussians}: Semantic, Spectral {3D} {Gaussian} Splatting for Multi-Spectral Scene Representation, Visualization and Analysis},
  journal = {ISPRS Journal of Photogrammetry and Remote Sensing},
  volume = {227},
  pages = {789--803},
  year = {2025},
  doi = {10.1016/j.isprsjprs.2025.06.008}
}

@inproceedings{takmaz2023openmask3d,
  author = {Takmaz, Ayca and Fedele, Elisabetta and Sumner, Robert and Pollefeys, Marc and Tombari, Federico and Engelmann, Francis},
  title = {{OpenMask3D}: Open-Vocabulary {3D} Instance Segmentation},
  booktitle = {Advances in Neural Information Processing Systems 36},
  pages = {68367--68390},
  year = {2023},
  doi = {10.52202/075280-2989}
}

@inproceedings{wang2025uavscenes,
  author = {Wang, Sijie and Li, Siqi and Zhang, Yawei and Yu, Shangshu and Yuan, Shenghai and She, Rui and Guo, Quanjiang and Zheng, JinXuan and Howe, Ong Kang and Chandra, Leonrich and Srijeyan, Shrivarshann and Sivadas, Aditya and Aggarwal, Toshan and Liu, Heyuan and Zhang, Hongming and Chen, Chujie and Jiang, Junyu and Xie, Lihua and Tay, Wee Peng},
  title = {{UAVScenes}: A Multi-Modal Dataset for {UAVs}},
  booktitle = {Proceedings of the IEEE/CVF International Conference on Computer Vision},
  pages = {28946--28958},
  year = {2025},
  doi = {10.1109/ICCV51701.2025.02688}
}

@article{wang2026openurban3d,
  author = {Wang, Chongyu and Jing, Kunlei and Zhu, Jihua and Wang, Di},
  title = {{OpenUrban3D}: Label-Free Open-Vocabulary Semantic Segmentation of Large-Scale Urban Point Clouds},
  journal = {IEEE Transactions on Geoscience and Remote Sensing},
  volume = {64},
  pages = {1--17},
  year = {2026},
  doi = {10.1109/TGRS.2026.3670962}
}

@inproceedings{wang2026vala,
  author = {Wang, Sen and Li, Kunyi and Liang, Siyun and Alegret, Elena and Ma, Jing and Navab, Nassir and Gasperini, Stefano},
  title = {Visibility-Aware Language Aggregation for Open-Vocabulary Segmentation in {3D} {Gaussian} Splatting},
  booktitle = {2026 International Conference on {3D} Vision ({3DV})},
  pages = {1791--1800},
  year = {2026},
  doi = {10.1109/3DV69130.2026.00170}
}

@inproceedings{wu2024opengaussian,
  author = {Wu, Yanmin and Meng, Jiarui and Li, Haijie and Wu, Chenming and Shi, Yahao and Cheng, Xinhua and Zhao, Chen and Feng, Haocheng and Ding, Errui and Wang, Jingdong and Zhang, Jian},
  title = {{OpenGaussian}: Towards Point-Level {3D} {Gaussian}-Based Open Vocabulary Understanding},
  booktitle = {Advances in Neural Information Processing Systems 37},
  pages = {19114--19138},
  year = {2024},
  doi = {10.52202/079017-0604}
}

@misc{yan2026outlangsplat,
  author = {Yan, Xia and Wu, He and Xu, Yanghui and Wu, Zizhao and Chen, Jiazhou},
  title = {{OutLangSplat}: {3D} Language {Gaussian} Splatting for {UAV} Outdoor Scenes},
  howpublished = {arXiv preprint arXiv:2608.04560},
  year = {2026},
  doi = {10.48550/arXiv.2608.04560}
}

@inproceedings{ye2025gaussiangrouping,
  author = {Ye, Mingqiao and Danelljan, Martin and Yu, Fisher and Ke, Lei},
  title = {{Gaussian Grouping}: Segment and Edit Anything in {3D} Scenes},
  booktitle = {Computer Vision -- ECCV 2024},
  series = {Lecture Notes in Computer Science},
  volume = {15087},
  publisher = {Springer},
  address = {Cham},
  pages = {162--179},
  year = {2025},
  doi = {10.1007/978-3-031-73397-0_10}
}

@article{zhang2024georsclip,
  author = {Zhang, Zilun and Zhao, Tiancheng and Guo, Yulong and Yin, Jianwei},
  title = {{RS5M} and {GeoRSCLIP}: A Large-Scale Vision-Language Dataset and a Large Vision-Language Model for Remote Sensing},
  journal = {IEEE Transactions on Geoscience and Remote Sensing},
  volume = {62},
  pages = {1--23},
  year = {2024},
  doi = {10.1109/TGRS.2024.3449154}
}

@inproceedings{zhou2024feature,
  author = {Zhou, Shijie and Chang, Haoran and Jiang, Sicheng and Fan, Zhiwen and Zhu, Zehao and Xu, Dejia and Chari, Pradyumna and You, Suya and Wang, Zhangyang and Kadambi, Achuta},
  title = {{Feature 3DGS}: Supercharging {3D} {Gaussian} Splatting to Enable Distilled Feature Fields},
  booktitle = {Proceedings of the IEEE/CVF Conference on Computer Vision and Pattern Recognition},
  pages = {21676--21685},
  year = {2024},
  doi = {10.1109/CVPR52733.2024.02048}
}

@article{zuo2025fmgs,
  author = {Zuo, Xingxing and Samangouei, Pouya and Zhou, Yunwen and Di, Yan and Li, Mingyang},
  title = {{FMGS}: Foundation Model Embedded {3D} {Gaussian} Splatting for Holistic {3D} Scene Understanding},
  journal = {International Journal of Computer Vision},
  volume = {133},
  number = {2},
  pages = {611--627},
  year = {2025},
  doi = {10.1007/s11263-024-02183-8}
}

\clearpage
\renewcommand*{\theHtable}{appendix.\Alph{section}.\arabic{table}}
\renewcommand*{\theHfigure}{appendix.\Alph{section}.\arabic{figure}}
\renewcommand*{\theHequation}{appendix.\Alph{section}.\arabic{equation}}
\appendix
\setcounter{table}{0}
\section{Model architecture and implementation details}
\label{app:details}

Table~\ref{tab:networks} summarizes the network architectures. The region attribute network and the query routing network are shared across scenes. Each scene has its own codebook and learns the remaining networks independently.

\begin{table}[!ht]
 \centering
 \caption{Network architectures and parameter sharing. Layer widths include the input and output dimensions. The input dimension $d$ of the region attribute network is 1,024 for Git-RSCLIP and 512 for OpenCLIP. Fully connected hidden layers use SiLU activations. The shared networks apply layer normalization before the first hidden activation.}
 \label{tab:networks}
 \small
 \setlength{\tabcolsep}{3pt}
 \begin{tabularx}{\linewidth}{@{}lll>{\raggedright\arraybackslash}X@{}}
 \toprule
 Network & Layer widths & Scope & Function \\
 \midrule
 Region attributes $\mathcal F_{\mathrm{attr}}$ & $d\to128\to64\to8$ & All scenes & Estimate region shape, position and appearance \\
 Query routing $\mathcal F_{\mathrm{route}}$ & \begin{tabular}[t]{@{}l@{}}$53\to7$ in parallel with\\$53\to64\to32\to7$\end{tabular} & All scenes & Weight appearance responses at multiple scales \\
 \midrule
 VRC view scoring & \begin{tabular}[t]{@{}l@{}}$5\to1$ in parallel with\\$5\to24\to12\to1$\end{tabular} & Per scene & Predict fusion weights for individual views \\
 CLC codeword attention $\mathcal F_{\mathrm c}$ & $4\to16\to2$ & Per scene & Refine text embeddings using codeword co-occurrence and appearance \\
 CASD decoder $\mathcal F_{\mathrm{dec}}$ & $10\to96\to96\to64\to7$ & Per scene & Balance codeword and appearance responses \\
 CASD Gaussian residual $\mathcal F_{\mathrm{res}}$ & $9\to24\to12\to3$ & Per scene & Adjust each Gaussian's foreground score \\
 CASD coverage calibration $\mathcal F_{\mathrm{cal}}$ & $17\to96\to96\to64\to5$ & Per scene & Set the decision boundary and scale from the projected distribution \\
 \bottomrule
 \end{tabularx}
\end{table}

\subsection{Observation selection and view scoring}
\label{app:vrc}

We consider Gaussians that contribute to alpha compositing at their projected centers. We retain those with camera-space depth $d_{iv}>0.1$ whose projected centers fall inside the image after rounding. Let $\bar d_v$ denote their median depth. We normalize the horizontal and vertical coordinates by the image width and height, respectively. The distance to the nearest image edge in these coordinates is $b_{iv}$.
The geometric factor in Eq.~\eqref{eq:observation} is
\begin{equation}
 \xi_{iv}=\left|\log\,[d_{iv}/\bar d_v]_{0.1}^{10}\right|,\qquad
 \Gamma_{iv}=\left[\exp\!\left(-0.35[\xi_{iv}-0.6]_+^2\right)\right]_{0.35}^{1}
             \,[b_{iv}/0.05]_{0.25}^{1}.
 \label{eq:app-geom}
\end{equation}
We retain observations with $h_{iv}\Gamma_{iv}>10^{-4}$ and $c_{iv}>10^{-4}$.
We standardize the norm $\|\tilde{\mathbf o}_{iv}\|_2$ of the centered observation within view $v$, using a minimum standard deviation of $0.02$. Clipping the result to $[-2,2]$ gives $\delta_{iv}$.

We initialize the linear coefficients in Eq.~\eqref{eq:fusion} as $\boldsymbol\theta_{\mathrm v}^{(0)}=(1,-1,-0.5,1.8,0.9)^\top$. The input to the residual network is
\[
 \boldsymbol\phi^{\mathrm{res}}_{iv}=\left(
  \frac{\log\max(c_{iv},0.005)+2}{2},\
  \frac{\log d_{iv}-4}{2},\
  \frac{\log m_{iv}}{2},\
  \frac{\delta_{iv}}{2},\
  \rho_{iv}
 \right)^\top.
\]

\subsection{Region attributes, appearance responses and query routing}
\label{app:route}

\noindent\textbf{Text encoding.}
In the main experiments, we directly encode 64 training descriptions, 32 background reference terms, and the raw queries. The reference terms, including \emph{water}, \emph{vegetation}, and \emph{sky}, give a common baseline for all queries.

The four-template ensemble uses \texttt{\{\}}, \texttt{an aerial photograph of \{\}}, \texttt{a satellite view of \{\}} and \texttt{a drone image of \{\}}. We normalize the mean of the four unit vectors. In Table~\ref{tab:templates}, we train COS-GS from scratch with supervision derived from either raw text or the ensemble. For the latter model, we keep weights and background reference terms fixed when changing query templates.

\noindent\textbf{Attribute measurements.}
Starting with the first frame in the sequence of fitting views, we sample every third frame and extract regions only from sampled frames that belong to the observation views.
On a grid with a stride of 4 pixels, we denote the number of samples in region $r$ by $n_r$ and the total number in the image by $n_v$. We retain regions with $n_r\geq4$.
Let $P_r$ be the region perimeter on the grid, $\Sigma_r$ the covariance matrix of the coordinates in the region, $\lambda_1\geq\lambda_2$ its eigenvalues and $\bar y_r$ the relative vertical coordinate of the centroid.
Let $\mathbf v_r$ be the mean of the 384-dimensional unit DINOv2 features within the region and $\bar{\mathbf v}$ the mean of $\mathcal N(\mathbf v_r)$ over all regions in the scene. The measured attribute vector is
\begin{equation}
 \mathbf y_r=\left(
 \log\frac{n_r}{n_v},\
 \frac{1}{2}\log\frac{2\lambda_1+1}{2\lambda_2+1},\
 \log\frac{P_r}{\sqrt{n_r}},\
 \operatorname{asinh}\!\left(1-\frac{12\sqrt{\det\Sigma_r}}{n_r}\right),\
 \bar y_r,\ \|\mathbf v_r\|_2,\ \cos(\mathbf v_r,\bar{\mathbf v}),\ \log n_r
 \right)^\top .
 \label{eq:app-attributes}
\end{equation}
The first four entries describe relative area, elongation and shape. The last four describe position, appearance consistency, similarity to the typical scene appearance and the number of samples.
The region attribute network regresses these measurements after standardization by dimension across scenes. We exclude views whose indices are multiples of 5 when estimating the standardization parameters and computing the attribute regression loss.

\noindent\textbf{Region statistics.}
For region-level vision--language features $\mathbf u_j$ in a scene, we compute $\omega_j=\operatorname{softmax}_j(110\,\mathbf u_j^\top\mathbf t_q)$ and use $\omega_j$ to weight the mean and standard deviation of the predicted attributes.
We concatenate four 8-dimensional vectors in order, namely the average of the scene means, the current scene mean, the average of the within-scene standard deviations and the standard deviation of the scene means. Appending $\log\sum_j\omega_j^2$ and $\max_j(110\,\mathbf u_j^\top\mathbf t_q)$ for the current scene yields 34 region statistics.

\noindent\textbf{Local appearance responses.}
Training on sampled Gaussians uses only observation views, whereas full-scene inference uses all fitting views. At each stage, we reindex the available views and divide them into blocks of eight frames. Odd and even blocks form two groups. For cross-fitting, we estimate the parameters for one group from the middle four frames of each block in the other group.
We consider small regions covering at least 12 pixels and at most $2.5\%$ of the image. We subtract the respective within-view medians from the direct cosine similarity and the background-corrected score in Eq.~\eqref{eq:margin}. Their weighted sum, with weights $0.65$ and $0.35$, gives the ranking score $s_j^{\mathrm{loc}}$.
The weighted mean of the top 48 region descriptors, with weights $\operatorname{softmax}_j(35s_j^{\mathrm{loc}})$, gives $\mathbf m$.
Let $\mathbf m_0$ and $\Sigma_0$ be the sample mean and covariance of image patch features. The corrected prototype direction is $\mathcal N((\Sigma_0+0.0015I)^{-1}(\mathbf m-\mathbf m_0))$.

We estimate one prototype from all available views and one from the opposite group. Using the same two sets of samples, we fit two ridge regressions to the mean of the two centered matching scores.
For each prototype, we compute its cosine similarity to centered patch features. We standardize each similarity and regression response over the patch samples and clip the results to $[-3,14]$. We sample these responses at valid projected centers with $h_{iv}>10^{-4}$ and average them across views with weights $\sqrt{h_{iv}}$.
The two prototype responses are $\mathbf F$ and $\mathbf P$, respectively. The mean of the two regression responses is $\mathbf R$.

\noindent\textbf{Broad appearance response.} $\mathbf W$ draws on regions at all scales. During training, we fit a ridge regression with an intercept to predict the background-corrected score from normalized region appearance features. For each Gaussian, we sum the local features across views, normalize the sum and use it to predict a response. We standardize the predictions over valid Gaussians and clip them to $[-4,6]$.
At full-scene inference, the weight of each region is proportional to the square root of its sample count, with weights normalized within each image. We cross-fit the ridge regression between the two groups using the mean of the direct similarity and the background-corrected score as the target.
We standardize patch responses and clip them to $[-3,5]$. For pixels with a cumulative contribution of at least $0.08$, we backproject the responses onto the Gaussians using the transpose of the operator in Eq.~\eqref{eq:render}. We divide the result by the accumulated backprojection weight plus a regularization term equal to $0.05$ times the median nonzero accumulated weight.

\noindent\textbf{Scene statistics and routing.}
We sample every 31st Gaussian and retain valid samples. For each of $\mathbf r_0,\mathbf F,\mathbf W$, we compute the mean, standard deviation, skewness, log of the standardized fourth moment and maximum standardized value. To these 15 statistics we append the correlations for $(\mathbf r_0,\mathbf F)$, $(\mathbf r_0,\mathbf W)$, $(\mathbf F,\mathbf P)$ and $(\mathbf W,\mathbf F)$, giving 19 scene statistics.
We concatenate the region statistics followed by the scene statistics. With indices starting at 1, we multiply entries 33--34 by $0.05$ and entries 35--36 by $16$. We apply the inverse hyperbolic sine to entries 37--41 and 43--49 and leave the remaining entries unchanged.
Adding the linear output of $\mathcal F_{\mathrm{route}}$ to its $\tanh$-transformed residual gives $\mathbf u^{\mathrm r}$. We then compute
\[
 \mathbf a=\operatorname{softmax}(1.5\,\mathbf u^{\mathrm r}_{1:4}),\qquad
 (\gamma_{\mathrm{loc}},\gamma_{\mathrm{cv}})^\top=\operatorname{sigm}(\mathbf u^{\mathrm r}_{5:6}),\qquad
 b_q=1.5\tanh(u^{\mathrm r}_7).
\]
When the weights are diffuse, we reduce the suppression of weak responses by a negative bias. We set $\epsilon=0.75(1-\|\mathbf a\|_2^2)(1-\gamma_{\mathrm{loc}})(1-a_3)$ and linearly interpolate $\mathbf a$ and $b_q$ by a fraction $\epsilon$ toward $(1,0,0,0)^\top$ and $|b_q|$, respectively.
This gives the appearance response $\mathbf e_q$ used by CLC. In CASD, the decoder output $\eta_{\mathrm{reg}}$ controls the contribution of the small-region regression response $\mathbf R$ to $\mathbf e'$ through
\begin{equation}
 \begin{aligned}
 \mathbf e_q&=(1-\gamma_{\mathrm{loc}})\mathbf W+\gamma_{\mathrm{loc}}\left[\left(1-\frac{\gamma_{\mathrm{cv}}}{2}\right)\mathbf F+\frac{\gamma_{\mathrm{cv}}}{2}\mathbf P\right],\\
 \mathbf e'&=\mathbf e_q+\eta_{\mathrm{reg}}\gamma_{\mathrm{loc}}(\mathbf R-\mathbf e_q).
 \end{aligned}
 \label{eq:app-appearance}
\end{equation}

\subsection{Scene language calibration and coverage-aware decoding}
\label{app:casd}

\noindent\textbf{Codeword attention and numerical stability.}
In Eq.~\eqref{eq:pooling}, we bound the variance $\sigma_k^2$ from below by $\varepsilon_0=10^{-10}$ and the denominator for row normalization of the co-occurrence matrix by $10^{-6}$. During backpropagation, we treat $\sigma_k$ as a constant.
For each query, $Z$ standardizes the scores across all codewords with a minimum standard deviation of $10^{-3}$, then clips them to $[-4,4]$. The operator $Z_*$ only standardizes the scores, with a minimum standard deviation of $10^{-5}$.
Let $\mathbf u_s=Z(\mathbf s_0)$ and $\mathbf v_s=PZ(\boldsymbol\mu)$. The attention scores and step size in Eq.~\eqref{eq:clc} are given by
\begin{equation}
 \begin{aligned}
  \bigl(\Delta_k^{\mathrm a},\,\Delta_k^{\mathrm g}\bigr)^\top
    &=\tanh\mathcal F_{\mathrm c}\bigl(u_{sk},\,v_{sk},\,u_{sk}v_{sk},\,|u_{sk}-v_{sk}|\bigr),\\
  \mathcal A_{\mathrm c}(\mathbf u_s,\mathbf v_s)
    &=1.5\,Z_*(\mathbf u_s+0.5\mathbf v_s)+0.85\,\boldsymbol\Delta^{\mathrm a},\\
  \eta_q&=0.1\bigl(1+0.35\,\boldsymbol\pi^\top\boldsymbol\Delta^{\mathrm g}\bigr).
 \end{aligned}
 \label{eq:app-clc}
\end{equation}

\noindent\textbf{Reference response and decoder parameters.}
To isolate the feedback from the codebook to the text embedding, we compute codeword attention from the initial text matches alone, excluding appearance information. The resulting reference response is
\begin{equation}
 \begin{aligned}
 \boldsymbol\pi_{\mathrm{ref}}&=\operatorname{softmax}(1.5\, Z_*(\mathbf s_0)),\\
 \mathbf t_{\mathrm{ref}}&=\mathbf t_q+0.1\,\mathcal N(D^\top\boldsymbol\pi_{\mathrm{ref}}-\bar{\mathbf d}),\qquad
 \mathbf r_{\mathrm{ref}}=A(D\mathbf t_{\mathrm{ref}}-\mathbf b_D).
 \end{aligned}
 \label{eq:app-ref}
\end{equation}
We set $p_{\mathrm{ref}}=S(\mathbf r_{\mathrm{ref}})$ and initialize $(\tau,\kappa)$ in Eq.~\eqref{eq:support} to $(0.05,\log 1500)$.
During training, we estimate $p_{\mathrm{ref}}$ and $p$ from the current batch. For full-scene inference, we sample the Gaussians at a stride of 23 and estimate both fractions from the valid samples.
The mean base response $\bar r=|\mathcal I|^{-1}\sum_{i\in\mathcal I}r_i$ uses all valid rows of the current assignment matrix.
With $J(x)=\log(1+x)$, we write the input and output of $\mathcal F_{\mathrm{dec}}$ in the order
\[
 \begin{aligned}
 \mathbf x_{\mathrm{dec}}&=(a_1,a_2,a_3,a_4,\gamma_{\mathrm{loc}},\gamma_{\mathrm{cv}},b_q,
       J(100p_{\mathrm{ref}}),J(100p),\bar r)^\top,\\
 \boldsymbol\psi^{\mathrm{dec}}&=(\theta_s,\theta_e,\theta_l,b_z,\zeta_q,z_{\mathrm{prior}},\eta_{\mathrm{reg}})^\top .
 \end{aligned}
\]

\noindent\textbf{Appearance and local contrast.}
In Eq.~\eqref{eq:posterior}, we use $\log\max(A_{ik},\varepsilon_0)$ for the log prior and clip the likelihood term in parentheses to $[-4,4]$ before applying softmax over $\mathcal K_i$. In Eq.~\eqref{eq:mixture}, we clip the probability to $[10^{-6},1-10^{-6}]$ before taking the log odds. The two appearance terms in Eq.~\eqref{eq:mixture} are
\begin{equation}
 \begin{aligned}
 E_{ik}&=\left((1-\zeta_q)\mu_k+
  \frac{e'_i-\mu_k}{1+\zeta_q([\sigma_k]_{0.45}^{1.6}-1)}\right)
  \left(1+\beta_4\zeta_q\tanh(\beta_5 \tilde s_{qk})\right),\\
 L_{ik}&=\beta_6\bigl(F_i^{\mathrm{loc}}-U_i s_{qk}\bigr)+C_i^{\mathrm{loc}}.
 \end{aligned}
 \label{eq:app-casd}
\end{equation}
We initialize $(\beta_1,\ldots,\beta_6)$ in Eqs.~\eqref{eq:posterior} and~\eqref{eq:app-casd} to $(0.6,0.5,0.35,0.6,0.6,0.5)$.
Training on sampled Gaussians sets $L_{ik}=0$, so the gradient of $\beta_6$ is zero and its value at inference remains $0.5$.

At full-scene inference, we use observations with $h_{iv}>10^{-4}$ and valid projections.
At each projected center, we select the smallest valid region with area $n_s\ge 6$ pixels and area fraction $a_s<4\%$. Its weight is $\sqrt{h_{iv}}\,[(0.04-a_s)/0.03]_0^1\sqrt{\min(n_s/16,1)}$.
Let $m_i^{\mathrm{loc}}$ denote the sum of these weights over views. Summing $\sqrt{h_{iv}}$ over views in which the Gaussian is visible gives $m_i^{\mathrm{all}}$. We define the support as $U_i=\sqrt{m_i^{\mathrm{loc}}/m_i^{\mathrm{all}}}\bigl(1-\exp(-2m_i^{\mathrm{loc}})\bigr)$. The response $F_i^{\mathrm{loc}}$ is the weighted mean of the region matching scores multiplied by $U_i$. If no small region is valid, $L_{ik}=0$.
To compute $C_i^{\mathrm{loc}}$, we subtract two references separately from the small-region matching score. One is the combined score of surrounding and larger regions, and the other is the median region score in the image. We take the smaller difference and clip it to $[0,0.12]$.
For pairs of views at least two frames apart, we compute the weighted mean of the products of their clipped differences, take the square root and multiply by $U_i$.

\noindent\textbf{Gaussian score correction and spatial completion.}
Let $\bar e_i=(A\boldsymbol\mu)_i$. The residual network uses local responses and codeword assignment statistics to correct the Gaussian score according to
\begin{equation}
 \begin{aligned}
 \mathbf x_i&=\bigl(z_i^*/3,\,10r_i,\,\bar e_i,\,e'_i,\,e'_i-\bar e_i,\,
   \operatorname{sigm}((r_i-0.05)/0.008),\,1-\textstyle\sum_k A_{ik}^2,\,a_1,\,a_4\bigr)^\top,\\
 (u_i^{\mathrm g},u_i^{\mathrm b},u_i^{\mathrm m})^\top&=\tanh\mathcal F_{\mathrm{res}}(\mathbf x_i),\\
 z_i^0&=z_i^*+\alpha_{\mathrm{res}}\bigl(u_i^{\mathrm g} z_i^*+u_i^{\mathrm b}
                      +u_i^{\mathrm m}(e'_i-\bar e_i)\bigr).
 \end{aligned}
 \label{eq:app-res}
\end{equation}
We initialize the learnable residual amplitude $\alpha_{\mathrm{res}}$ to $0.12$.
At full-scene inference, we compute the distance between the $2.5$th and $97.5$th percentiles of the sampled valid Gaussian centers along each axis. We use the largest of these distances as the reference length and construct voxel grids with side lengths of $1/32$, $1/96$ and $1/256$ of this length, in that order.
For Gaussians without valid observations, we initialize the score to $z_i^0=z_{\mathrm{prior}}$. At each resolution, we average the previous estimate, with weight 2, and the scores of observed Gaussians in the same voxel, weighted by their opacities.
Gaussians whose scores have been filled in do not propagate information to other Gaussians. With $z_i^{\mathrm{vox}}$ denoting the estimate at the finest resolution, $\tilde z_i=(1-\gamma_{\mathrm{loc}})z_i^{\mathrm{vox}}+\gamma_{\mathrm{loc}}z_i^0$. Observed Gaussians retain $\tilde z_i=z_i^0$.

\noindent\textbf{Projection statistics.}
In the joint soft fraction $p_{\mathrm{joint}}=\sqrt{\max(\varepsilon_0,p\,S(\mathbf y_r))}$, the product under the square root has a lower bound of $\varepsilon_0=10^{-10}$. We sample the rendered projections from up to 24 selected fitting views at a stride of 9 pixels. We initialize two cluster centers at the 1st and 99th percentiles of $\mathbf y_z$. For the three-cluster partition, we add the median as the third initial center. Both partitions use 14 iterations of nearest-center assignment and cluster mean updates.
Let $\nu_1,\nu_2,\nu_3$ denote the three cluster centers in ascending order. We define the ratio of adjacent gaps as $r_\Delta=(\nu_2-\nu_1)/\max(\Delta_3,10^{-5})$ and the ratio of the joint soft fraction to the coverage of the highest-response cluster as $r_p=p_{\mathrm{joint}}/\max(A_3^{\mathrm{img}},10^{-5})$.
The input to the coverage calibration network is
\[
 \begin{aligned}
 \mathbf x_{\mathrm{cal}}=\big(&a_1,a_3,\gamma_{\mathrm{loc}},\gamma_{\mathrm{cv}},J(1000p_{\mathrm{joint}}),
    m_2,\Delta_2,A_2^{\mathrm{img}},\nu_1,\nu_2,\nu_3,\Delta_3,A_3^{\mathrm{img}},\\
 &J(r_\Delta),J(r_p),J(100A_3^{\mathrm{img}}),J(100A_2^{\mathrm{img}})\big)^\top .
 \end{aligned}
\]
In Eq.~\eqref{eq:calibration}, the sample means and standard deviations of the projected responses bring the two sets of scores to a common scale via
\[
 T(x)=\overline y_z+\frac{\operatorname{sd}(\mathbf y_z)}
          {\max(\operatorname{sd}(\mathbf y_e),10^{-4})}(x-\overline y_e).
\]

\noindent\textbf{Empirical estimates and learned corrections.}
The decoder parameters and the coverage calibration parameters each combine an empirical function $\boldsymbol\psi_0$ with a bounded residual according to
\begin{equation}
 \boldsymbol\psi=\boldsymbol\psi_0(\mathbf x)+0.45\,\mathbf s_{\mathrm{res}}\odot
       \tanh H_{\mathrm{res}}(\mathbf x').
 \label{eq:head}
\end{equation}
Here $\odot$ denotes element-wise multiplication. The decoder and the coverage calibration module use separate residual networks $H_{\mathrm{res}}$. In the decoder, $\mathbf x=\mathbf x_{\mathrm{dec}}$ and $\mathbf x'=\mathbf x_{\mathrm{dec}}$. Coverage calibration uses $\mathbf x=\mathbf x_{\mathrm{cal}}$ for the empirical estimate and $\mathbf x'=[\mathbf x_{\mathrm{cal}}]_{-8}^8$ for the residual.
The respective residual scales are $(3,0.2,2,0.4,0.15,0.4,0.08)^\top$ and $(1.5,1,0.15,0.3,0.1)^\top$.
For brevity, we write $l=\gamma_{\mathrm{loc}}$ and $c=\gamma_{\mathrm{cv}}$. We define the smooth step function $g(x)=\operatorname{sigm}(55x)$, linear interpolation $I_t(x,y)=(1-t)x+ty$ and $U(x_1,\ldots,x_n)=1-\prod_j(1-x_j)$.

The empirical decoder uses the routing weights and the 3D soft fraction of high responses to balance the semantic and appearance terms. We define
\[
 \begin{aligned}
 u&=g((a_4+l)/2-0.35), & v&=u\,g(c-0.35), & f&=g(0.6-a_1),\\
 w&=[1-p/0.025]_+^2, & o&=[p/0.05]_0^1, & b&=a_2 f\bigl(o[-b_q]_++o-1\bigr).
 \end{aligned}
\]
In the same order as the entries of $\boldsymbol\psi^{\mathrm{dec}}$, the empirical decoder parameters are
\begin{equation}
 \boldsymbol\psi_0^{\mathrm{dec}}=
 \begin{pmatrix}
 I_v(15(1-0.8wu),3)\\
 I_v\bigl(I_u(0.6(1+a_1),0.04+0.36w),0.6\bigr)\\
 15(1-a_3)(1-o)f(1-u)\\
 I_v\bigl(b_q+I_u(b,-1.5w),0.13\bigr)\\
 I_v\bigl(I_u(0.75a_2/(1+p_{\mathrm{ref}}/0.035),0.05),0.5\bigr)\\
 I_v(15\bar r+b_q,3\bar r+0.13)\\
 v/3
 \end{pmatrix}.
 \label{eq:app-dec}
\end{equation}

The empirical coverage calibration uses the projected distribution to set the calibration strength, center and scale. For $P_*=p_{\mathrm{joint}}$ and $h=\nu_3$, we use the routing weights and response statistics to compute
\[
 \begin{aligned}
 n&=g(a_1-0.5), & s&=g(l-0.5), & d&=n(1-s),\\
 b_*&=(1-n)(1-s)(1-g(a_3-0.45)), & j&=g((r_\Delta-1)/2), & k&=g((P_*-0.05)/0.06).
 \end{aligned}
\]
The ratio $r_p$ affects the calibration strength, and $r_\Delta$ also controls the appearance mixing weight. The empirical estimate of the calibration strength is
\begin{equation}
 \begin{aligned}
 w_1&=d\,g((1.5-r_p)/2)\,U\bigl(g((h-3.5)/4)\,g((\Delta_3-2)/3),\\
    &\hspace{37mm}g((P_*-0.1)/0.1)\,g((h-2)/4),\,jk\,g((h-2)/4)\bigr),\\
 w_2&=b_* k\,g(m_2+0.25),\\
 w_3&=s(1-n)\,g((0.1-A_2^{\mathrm{img}})/0.1)\,g((\Delta_2-1.5)/2)\,
                 g((P_*-0.001)/0.002)\,g(h+0.25),\\
 w_4&=ns\,g((P_*-0.05)/0.05),\\
 G_0&=U(w_1,w_2,w_3,w_4)\bigl(1-s\,g(c-0.35)\bigr).
 \end{aligned}
 \label{eq:app-gate}
\end{equation}
With $D_*=\max(10^{-4},I_n(\Delta_2,\Delta_3))$, $K_*=6/[D_*]_{0.5}^{5}$ and $L(x)=\operatorname{logit}([x]_{0.002}^{0.998})$, the empirical coverage calibration parameters are
\begin{equation}
 \begin{aligned}
 \delta_0&=-0.08b_*+0.42ns-0.03d-0.8[\nu_1+0.85]_0^1(1-j)d-0.85/(D_*K_*),\\
 \boldsymbol\psi_0^{\mathrm{cal}}&=\bigl(L(G_0),L(n),\delta_0,\log(D_*K_*),[r_\Delta-0.8]_0^1d\bigr)^\top .
 \end{aligned}
 \label{eq:app-cal}
\end{equation}
Let $\boldsymbol\psi^{\mathrm{cal}}$ denote the coverage calibration output in Eq.~\eqref{eq:head}.
Applying a sigmoid to the first two entries yields $\beta_{\mathrm{gate}}$ and $\beta_{\mathrm{mix}}$. The third and fourth entries are $\delta_{\mathrm{sh}}$ and $\tau_{\mathrm{sc}}$, respectively. Clipping the last entry to $[0,1]$ gives $\omega_{\mathrm{app}}$.
We combine the cluster gaps and decision boundaries of the two partitions using their mixing weights to obtain
\[
 \Delta=\max\!\left(I_{\beta_{\mathrm{mix}}}(\Delta_2,\Delta_3),10^{-4}\right),\qquad
 m=I_{\beta_{\mathrm{mix}}}(m_2,m_3)+\delta_{\mathrm{sh}}\Delta .
\]

\subsection{Sampling and joint optimization}
\label{app:train}

\noindent\textbf{View selection and sampling.}
For the four public scenes, we sample the UAVScenes \texttt{interval5} sequences every 5 frames for AM Town and AM Valley and every 3 frames for HK Airport and HK Island. For AM Town, we retain only the first 500 sampled images. The view splits in Table~\ref{tab:datasets} of the main text refer to these sampled sequences.

From the fitting views of each scene, we randomly reserve 40 rendering supervision views and 8 monitoring views. The remaining 2,109 observation views across the seven scenes provide the inputs for fusion during training. All seeds, encoders, and ablation settings use the same split.

We randomly sample up to 140,000 Gaussians per scene. After shuffling the observation views, we retain up to 16 valid observations per Gaussian and discard Gaussians with fewer than two observations. For each rendering supervision view, we sample up to 4,096 visible Gaussians in advance and construct a supervision grid with a stride of 4 pixels.

We shuffle all 280 rendering supervision views at each epoch and use one view and 12 randomly selected training descriptions per step. For each seed, we train for 4 epochs, totaling 1,120 steps. The monitoring views track the rendering loss without contributing gradients. Inference uses the parameters from the final epoch.

\noindent\textbf{Loss functions.}
Let $\operatorname{sg}$ denote the stop-gradient operator and $\mathbf p_{iv}$ the grid point corresponding to the projected Gaussian center. We define $\mathcal D(X,Y)=\langle\rho_{\mathrm{sL1}}(\mathcal S(X)-\mathcal S(Y))\rangle$.
The minimum standard deviation in $\mathcal S$ is $10^{-3}$, and the transition point of the smooth $\ell_1$ loss is 1. The last three loss terms in Eq.~\eqref{eq:loss} are
\begin{equation}
 \begin{aligned}
  \mathcal L_{\mathrm{code}}&=\lambda_{\mathrm{rec}}\left\langle1-\widehat{\mathbf f}_i^\top\operatorname{sg}(\mathbf f_i)\right\rangle_i
    +\lambda_{\mathrm{con}}\left\langle1-\widehat{\mathbf f}_i^\top\mathbf f_i\right\rangle_i
    +\lambda_{\mathrm{mem}}\mathcal L_{\mathrm{mem}},\\
  \mathcal L_{\mathrm{align}}&=\lambda_{\mathrm{lang}}\mathcal D\bigl(r_i(q),\,\operatorname{sg}(M(\mathbf f_i,\mathbf t_q))\bigr)
    +\lambda_{\mathrm{cross}}\mathcal D\bigl(M(\widehat{\mathbf f}_i,\mathbf t_q),\,Y_{\mathbf p_{iv}q}\bigr),\\
  \mathcal L_{\mathrm{reg}}&=\lambda_{\mathrm{attr}}\mathcal L_{\mathrm{attr}}
    +\lambda_{\mathrm{stab}}\mathcal L_{\mathrm{stab}}
    +\lambda_{\mathrm{res}}\mathcal L_{\mathrm{res}}.
 \end{aligned}
 \label{eq:app-losses}
\end{equation}
The two cosine losses have the same value but different gradient paths. The reconstruction term stops gradients only through the target $\mathbf f_i$. Gradients still reach VRC through $\widehat{\mathbf f}_i$ and $A$. The consistency term also allows the fused feature to move toward its codebook reconstruction.
We compute the second term of $\mathcal L_{\mathrm{align}}$ only for valid regions at projected Gaussian centers.

At each step, we randomly sample 1,024 regions and use the smooth $\ell_1$ loss to compute $\mathcal L_{\mathrm{attr}}$.
The stability loss $\mathcal L_{\mathrm{stab}}$ sums the mean squared deviation of the query routing output from its initial reference and $0.015$ times the mean squared deviation of VRC observation scores from the initial linear scores. The initial network computes the reference routing output from the measured region attributes and initial scene statistics.
The residual penalty $\mathcal L_{\mathrm{res}}$ sums the mean squares of the $\tanh$-transformed residuals from the two networks in Eq.~\eqref{eq:head}.

\noindent\textbf{Sampling cached features and updating the codebook.}
We divide the sampled Gaussians in each scene into 32 interleaved groups by index. At each step, VRC refreshes the cached features of one group in the current scene without computing gradients. We then draw 12,288 samples uniformly with replacement from the valid features refreshed so far. We assign each sample to its nearest codeword by cosine similarity. For each codeword, let $n_k$ be its sample count, bounded below by 1, and let $\bar n$ be the mean across codewords. With each sample weighted by $[(\bar n/n_k)^{0.75}]_{0.25}^{8}$, we take the weighted mean of the cosine reconstruction errors to obtain $\mathcal L_{\mathrm{mem}}$.

At each step, we clip the global gradient norm to 1 and update the learnable parameters with Adam. Table~\ref{tab:hyperparams} lists the loss weights and learning rates.
We reassign the same cached samples using the updated codebook. For each nonempty group, we normalize the sum of its features to obtain $\mathbf m_k$ and update the corresponding codeword as
\begin{equation}
 \mathbf d_k\leftarrow\mathcal N\!\left((1-\eta_t^{\mathrm{cb}})\mathbf d_k+\eta_t^{\mathrm{cb}}\mathbf m_k\right),
 \label{eq:centroid}
\end{equation}
where $\eta_t^{\mathrm{cb}}=0.15+0.09[6-\lfloor t/7\rfloor]_+$ in the first epoch and $t$ is the global update index starting at zero. In subsequent epochs $e$, we use $\eta_t^{\mathrm{cb}}=0.15/e$. We exclude Eq.~\eqref{eq:centroid} from backpropagation.

\begin{table}[!ht]
 \centering
 \caption{Fixed loss weights in Eqs.~\eqref{eq:loss} and~\eqref{eq:app-losses} (left) and Adam learning rates by parameter group (right).}
 \label{tab:hyperparams}
 \small
 \setlength{\tabcolsep}{3pt}
 \renewcommand{\arraystretch}{1.1}
 \begin{tabular*}{\linewidth}{@{\extracolsep{\fill}}ll@{\hspace{2em}}ll@{}}
 \toprule
 Loss term & Weight & Parameter group & Adam learning rate \\
 \midrule
 $\lambda_{\mathrm{ren}}$ (rendering supervision) & $0.26$ & Region attributes $\mathcal F_{\mathrm{attr}}$ & $1.50\times10^{-3}$ \\
 $\lambda_{\mathrm{rec}}$ (codebook reconstruction) & $1.00$ & Scene codebook $D$ & $1.50\times10^{-4}$ \\
 $\lambda_{\mathrm{con}}$ (fusion consistency) & $0.30$ & Query routing, linear / residual & $3.76\times10^{-5}$ / $1.645\times10^{-4}$ \\
 $\lambda_{\mathrm{lang}}$ (language alignment) & $0.12$ & VRC scoring ($\boldsymbol\theta_{\mathrm v},\mathcal F_{\mathrm v}$) & $7.05\times10^{-4}$ \\
 $\lambda_{\mathrm{cross}}$ (cross-view consistency) & $0.10$ & CLC attention $\mathcal F_{\mathrm c}$ & $7.99\times10^{-4}$ \\
 $\lambda_{\mathrm{attr}}$ (attribute regression) & $0.70$ & CASD Gaussian residual $\mathcal F_{\mathrm{res}}$ and $\alpha_{\mathrm{res}}$ & $3.29\times10^{-4}$ \\
 $\lambda_{\mathrm{stab}}$ (prior stability) & $0.15$ & CASD decoder $\mathcal F_{\mathrm{dec}}$ and $\beta_{1:6}$ & $1.88\times10^{-4}$ \\
 $\lambda_{\mathrm{res}}$ (residual regularization) & $0.035$ & CASD coverage calibration $\mathcal F_{\mathrm{cal}}$ & $1.175\times10^{-4}$ \\
 $\lambda_{\mathrm{mem}}$ (frequency-balanced reconstruction) & $18.0$ & Soft fraction $(\tau,\kappa)$ & $9.40\times10^{-7}$ \\
 \bottomrule
 \end{tabular*}
\end{table}

\newpage
\section{Supplementary results and qualitative comparisons}
\label{app:exp}
\setcounter{table}{0}
\setcounter{figure}{0}

Tables~\ref{tab:app-per-scene} and~\ref{tab:app-absence} report segmentation accuracy and false-positive area by scene, respectively. Table~\ref{tab:app-queries} gives the results for each class, and Table~\ref{tab:app-scene-effects} compares the contributions of the three modules across scenes.

\begin{table}[!ht]
 \centering
 \caption{Per-scene mIoU (\%) under the unified evaluation protocol. COS-GS directly encodes the raw queries. Its results are averages over three seeds. Bold and underlined values indicate the best and second-best results in each scene, respectively.}
 \label{tab:app-per-scene}
 \small
 \setlength{\tabcolsep}{2.4pt}
 \renewcommand{\arraystretch}{1.04}
 \begin{tabular*}{\linewidth}{@{\extracolsep{\fill}}llccccccc@{}}
 \toprule
 \multirow{2}{*}{Method} & \multirow{2}{*}{Encoder} & \multicolumn{3}{c}{Self-collected scenes} & \multicolumn{4}{c}{UAVScenes} \\
 \cmidrule(lr){3-5}\cmidrule(l){6-9}
 & & \shortstack{WHU\\Campus} & \shortstack{Jiugong\\Mountain} & Jiedaokou & AM Town & AM Valley & HK Airport & HK Island \\
 \midrule
 \multirow{2}{*}{2D SAM} & OpenCLIP & 33.12 & 40.96 & 22.58 & 11.44 & 8.02 & 11.76 & 22.67 \\
  & Git-RSCLIP & 37.35 & 44.93 & 21.75 & 12.45 & 10.34 & 13.91 & 25.12 \\
 2D APE & APE & 24.03 & 37.77 & 15.25 & 16.48 & \underline{21.85} & \textbf{19.54} & 24.92 \\
 \midrule
 LERF & OpenCLIP & 27.32 & 28.73 & 29.51 & 13.29 & 10.36 & 10.80 & 14.39 \\
 Feature 3DGS & LSeg & 44.54 & 69.72 & 38.52 & 10.84 & 7.88 & 10.48 & 21.71 \\
 \addlinespace[1.8pt]
 \multirow{2}{*}{LangSplatV2} & OpenCLIP & 42.32 & 53.56 & 30.48 & 14.94 & 6.95 & 12.18 & 17.79 \\
  & Git-RSCLIP & 51.12 & 49.07 & 30.80 & \underline{18.23} & 7.19 & 16.22 & \underline{27.33} \\
 \addlinespace[1.8pt]
 \multirow{2}{*}{Occam's LGS} & OpenCLIP & 41.04 & 55.03 & 31.78 & 13.87 & 8.81 & 12.21 & 18.13 \\
  & Git-RSCLIP & 51.80 & 48.44 & 30.00 & 16.21 & 11.92 & 18.15 & 27.21 \\
 \addlinespace[1.8pt]
 \multirow{2}{*}{Dr. Splat} & OpenCLIP & 38.16 & 38.59 & 29.99 & 12.59 & 8.62 & 11.56 & 18.09 \\
  & Git-RSCLIP & 51.82 & 46.56 & 30.16 & 16.20 & 11.76 & 18.29 & \textbf{27.94} \\
 \addlinespace[1.8pt]
 \multirow{2}{*}{VALA} & OpenCLIP & 41.67 & 49.58 & 31.14 & 13.59 & 8.14 & 11.93 & 17.87 \\
  & Git-RSCLIP & 50.21 & 47.93 & 29.92 & 15.89 & 10.67 & 18.31 & 26.74 \\
 \addlinespace[1.8pt]
 \multirow{2}{*}{GOI} & Git-RSCLIP & 54.48 & 47.30 & 29.03 & 17.10 & 9.74 & 16.50 & 25.48 \\
  & APE & \underline{63.48} & \textbf{78.33} & 33.59 & 15.69 & 11.55 & 14.67 & 21.82 \\
 \midrule
 \multirow{2}{*}{COS-GS} & OpenCLIP & 54.91 & 54.86 & \textbf{42.62} & 12.31 & 20.76 & 18.26 & 22.20 \\
  & Git-RSCLIP & \textbf{68.04} & \underline{73.91} & \underline{41.61} & \textbf{25.43} & \textbf{24.74} & \underline{18.63} & 27.14 \\
 \bottomrule
 \end{tabular*}
\end{table}

\begin{table}[!ht]
 \centering
 \caption{Mean false-positive area for absent targets by ablation setting (\%, Git-RSCLIP, three seeds). A check mark ($\checkmark$) indicates an active module and a dash (--) an inactive one. Counts in parentheses give the numbers of target-absent samples. The final column weights all such samples equally. Bold values indicate column minima.}
 \label{tab:app-absence}
 \footnotesize
 \setlength{\tabcolsep}{2.2pt}
 \renewcommand{\arraystretch}{1.12}
 \begin{tabular*}{\linewidth}{@{\extracolsep{\fill}}ccccccccccc@{}}
 \toprule
 \multirow{2}{*}{VRC} & \multirow{2}{*}{CLC} & \multirow{2}{*}{CASD} & \shortstack{WHU\\Campus} & \shortstack{Jiugong\\Mountain} & Jiedaokou & AM Town & AM Valley & HK Airport & HK Island & Overall \\
 & & & (6) & (1) & (18) & (804) & (781) & (732) & (782) & (3,124) \\
 \midrule
 -- & -- & -- & 0.35 & 67.15 & 2.48 & 6.80 & 2.89 & 3.43 & 5.92 & 4.79 \\
 \addlinespace[3pt]
 $\checkmark$ & -- & -- & 0.41 & 66.99 & 5.10 & 7.01 & 3.28 & 3.34 & 6.22 & 5.02 \\
 -- & $\checkmark$ & -- & \textbf{0.30} & 62.75 & 6.09 & \textbf{6.19} & \textbf{2.66} & 3.53 & 5.98 & 4.64 \\
 -- & -- & $\checkmark$ & 0.35 & 67.99 & 3.32 & 6.51 & 2.89 & 2.92 & 5.84 & \textbf{4.59} \\
 \addlinespace[3pt]
 -- & $\checkmark$ & $\checkmark$ & 0.40 & 57.98 & 9.43 & 6.24 & 3.46 & 3.76 & 6.92 & 5.16 \\
 $\checkmark$ & -- & $\checkmark$ & 0.53 & 67.30 & 4.17 & 7.65 & 3.37 & \textbf{2.78} & \textbf{4.94} & 4.75 \\
 $\checkmark$ & $\checkmark$ & -- & 0.40 & 68.89 & \textbf{1.07} & 6.80 & 3.42 & 3.33 & 7.47 & 5.29 \\
 \addlinespace[3pt]
 $\checkmark$ & $\checkmark$ & $\checkmark$ & 1.01 & \textbf{2.06} & 2.94 & 7.20 & 4.42 & 3.49 & 5.03 & 5.05 \\
 \bottomrule
 \end{tabular*}
\end{table}

\clearpage
\begin{table}[!htb]
 \centering
 \caption{Mean IoU by query for COS-GS + Git-RSCLIP (\%, three seeds). Parentheses indicate the number of evaluation views in which the target is visible. A count of (0) indicates a query whose target is absent from every evaluation view of that scene. A dash (--) indicates a query omitted for that scene. The query \emph{vehicle} corresponds to the UAVScenes truck label.}
 \label{tab:app-queries}
 \small
 \setlength{\tabcolsep}{2pt}
 \renewcommand{\arraystretch}{1.01}
 \begin{tabular*}{\linewidth}{@{\extracolsep{\fill}}lccccccc@{}}
 \toprule
 Raw query & \shortstack{WHU\\Campus} & \shortstack{Jiugong\\Mountain} & Jiedaokou & AM Town & AM Valley & HK Airport & HK Island \\
 \midrule
building & 95.13\,(30) & 80.80\,(20) & 91.59\,(20) & -- & -- & -- & -- \\
vegetation & 93.12\,(30) & 82.50\,(20) & 66.01\,(20) & -- & -- & -- & -- \\
water & 42.27\,(24) & 43.56\,(20) & 0.00\,(5) & -- & -- & -- & -- \\
playground & 41.62\,(30) & -- & 1.79\,(18) & -- & -- & -- & -- \\
sky & -- & 88.80\,(19) & -- & -- & -- & -- & -- \\
road & -- & -- & 44.48\,(20) & -- & -- & -- & -- \\
bare land & -- & -- & 45.79\,(19) & -- & -- & -- & -- \\
\midrule
roof & -- & -- & -- & 53.74\,(58) & 27.26\,(38) & 19.74\,(19) & 40.48\,(12) \\
dirt motor road & -- & -- & -- & 0.15\,(57) & 0.80\,(45) & 5.34\,(25) & 0.13\,(12) \\
paved motor road & -- & -- & -- & 36.67\,(14) & (0) & 2.79\,(43) & (0) \\
river & -- & -- & -- & (0) & (0) & (0) & 43.71\,(51) \\
swimming pool & -- & -- & -- & 0.23\,(1) & 49.09\,(13) & (0) & (0) \\
bridge & -- & -- & -- & 4.87\,(2) & 1.21\,(12) & (0) & (0) \\
container & -- & -- & -- & (0) & (0) & 8.98\,(33) & (0) \\
airstrip & -- & -- & -- & (0) & (0) & 70.16\,(39) & (0) \\
traffic barrier & -- & -- & -- & (0) & (0) & 0.31\,(22) & 0.44\,(16) \\
green field & -- & -- & -- & 84.32\,(63) & 51.62\,(42) & 70.77\,(60) & 48.29\,(53) \\
wild field & -- & -- & -- & 14.10\,(33) & 66.90\,(57) & 2.44\,(27) & 53.63\,(55) \\
solar board & -- & -- & -- & 47.42\,(5) & (0) & (0) & (0) \\
umbrella & -- & -- & -- & 0.00\,(4) & (0) & 0.00\,(20) & (0) \\
transparent roof & -- & -- & -- & 42.15\,(21) & (0) & (0) & (0) \\
parking lot & -- & -- & -- & (0) & (0) & 6.83\,(21) & (0) \\
paved walk & -- & -- & -- & 45.52\,(6) & (0) & (0) & (0) \\
sedan & -- & -- & -- & 0.73\,(47) & 0.07\,(32) & 11.59\,(29) & 3.34\,(9) \\
vehicle & -- & -- & -- & 0.65\,(19) & 0.96\,(6) & 24.65\,(10) & (0) \\
 \bottomrule
 \end{tabular*}
\end{table}

\begin{table}[!htb]
 \centering
 \caption{Per-scene accuracy of the full model (\%) and conditional gains from individual modules (percentage points). Each gain is the mIoU of the full model minus the mIoU with only that module disabled. All settings use Git-RSCLIP and report averages over three seeds.}
 \label{tab:app-scene-effects}
 \small
 \setlength{\tabcolsep}{3pt}
 \renewcommand{\arraystretch}{1.03}
 \begin{tabular*}{\linewidth}{@{\extracolsep{\fill}}lccccrrr@{}}
 \toprule
 \multirow{2}{*}{Scene} & \multicolumn{4}{c}{Full model} & \multicolumn{3}{c}{Conditional mIoU gain} \\
 \cmidrule(lr){2-5}\cmidrule(l){6-8}
 & mIoU & F1 & AP & Boundary F1 & VRC & CLC & CASD \\
 \midrule
 WHU Campus & 68.04 & 73.92 & 76.11 & 65.92 & 6.76 & 3.10 & 12.36 \\
 Jiugong Mountain & 73.91 & 81.56 & 87.90 & 61.79 & 28.36 & 34.45 & 27.86 \\
 Jiedaokou & 41.61 & 49.69 & 52.93 & 35.55 & 6.10 & 8.25 & 6.39 \\
 AM Town & 25.43 & 31.67 & 35.39 & 17.49 & $-0.38$ & 2.59 & 1.26 \\
 AM Valley & 24.74 & 31.44 & 35.73 & 16.94 & 1.05 & 0.31 & 0.77 \\
 HK Airport & 18.63 & 24.53 & 32.90 & 10.10 & 0.36 & $-3.27$ & $-1.76$ \\
 HK Island & 27.14 & 34.94 & 36.87 & 8.35 & $-1.82$ & 1.04 & $-2.80$ \\
 \bottomrule
 \end{tabular*}
\end{table}

\clearpage
\noindent\textbf{Grouping pixels by cross-view disagreement.}
For Gaussians with at least three valid fitting views, we compute semantic consistency in each view using Eq.~\eqref{eq:loo} and measure disagreement as the mean of $1-\rho_{iv}$ over views. At each evaluation pixel, we average these values using the rendering contributions in Eq.~\eqref{eq:contribution} as weights. We retain only pixels for which these Gaussians contribute a total weight greater than $0.08$.

Within each target-visible sample, we separate valid foreground and background pixels using the annotations and compute the median disagreement for each set. Pixels above the corresponding median form the high-disagreement group, and the rest form the low-disagreement group. Requiring at least 4 pixels each in the foreground and background and all four groups to be nonempty leaves 1,417 samples covering 54 scene--query pairs.

Both models use the same pixel groups. The fraction of pixels predicted as foreground in each group gives foreground recall or the background false-positive rate. We average over target-visible views, queries, scenes and seeds in that order. Adding VRC reduces the background false-positive rate from $10.68\%$ to $8.73\%$ for low disagreement and from $9.57\%$ to $7.25\%$ for high disagreement.

\noindent\textbf{Three descriptions of the same target.}
Table~\ref{tab:app-text-levels} covers the four classes in Fig.~\ref{fig:query-text} and solar panels in AM Town. For each target-visible view, we measure the fraction of valid pixels predicted as foreground (area) and the fraction of annotated target pixels correctly detected (recall). We average each metric over views and then over seeds.

\begin{table}[!htb]
 \centering
 \caption{Segmentation results for three descriptions of each target (\%, Git-RSCLIP). Parentheses give the number of target-visible views. We report means over three seeds and the sample standard deviation for IoU.}
 \label{tab:app-text-levels}
 \small
 \setlength{\tabcolsep}{3pt}
 \renewcommand{\arraystretch}{1.03}
 \begin{tabularx}{\linewidth}{@{}ll>{\raggedright\arraybackslash}Xrrr@{}}
 \toprule
 Scene & Description & English query & Area & Recall & IoU \\
 \midrule
 WHU Campus (30) & Class name & vegetation & 45.01 & 96.97 & $93.12\pm0.20$ \\
  & Scene context & vegetation on a university campus & 47.86 & 97.67 & $88.95\pm0.60$ \\
  & Object details & vegetation on a university campus, including trees, shrubs and grass & 46.30 & 94.95 & $87.14\pm0.32$ \\
 \midrule
 Jiedaokou (20) & Class name & building & 59.83 & 94.31 & $91.59\pm0.15$ \\
  & Scene context & building in an urban district & 62.18 & 96.72 & $92.67\pm0.10$ \\
  & Object details & building in an urban district, including its visible roof and facades & 60.85 & 95.30 & $92.00\pm0.19$ \\
 \midrule
 HK Island (53) & Class name & green field & 14.02 & 48.44 & $48.29\pm1.19$ \\
  & Scene context & green field on a coastal island & 27.06 & 73.77 & $59.15\pm3.01$ \\
  & Object details & green field on a coastal island with a continuous or patchy cover of green vegetation & 20.68 & 80.34 & $72.67\pm0.86$ \\
 \midrule
 Jiugong Mountain (19) & Class name & sky & 21.48 & 97.22 & $88.80\pm0.02$ \\
  & Scene context & sky in a mountain landscape & 65.32 & 100.00 & $31.74\pm0.27$ \\
  & Object details & sky in a mountain landscape, including clear sky and clouds above the ridges & 14.26 & 71.35 & $71.32\pm0.75$ \\
 \midrule
 AM Town (5) & Class name & solar board & 1.30 & 71.31 & $47.42\pm1.07$ \\
  & Scene context & solar board in a rural settlement & 6.40 & 79.22 & $12.69\pm6.03$ \\
  & Object details & solar board in a rural settlement with a rectangular surface divided into a grid of cells & 0.94 & 68.30 & $48.53\pm1.36$ \\
 \bottomrule
 \end{tabularx}
\end{table}

\begin{figure}[!ht]
  \centering
  \includegraphics[width=0.83\linewidth]{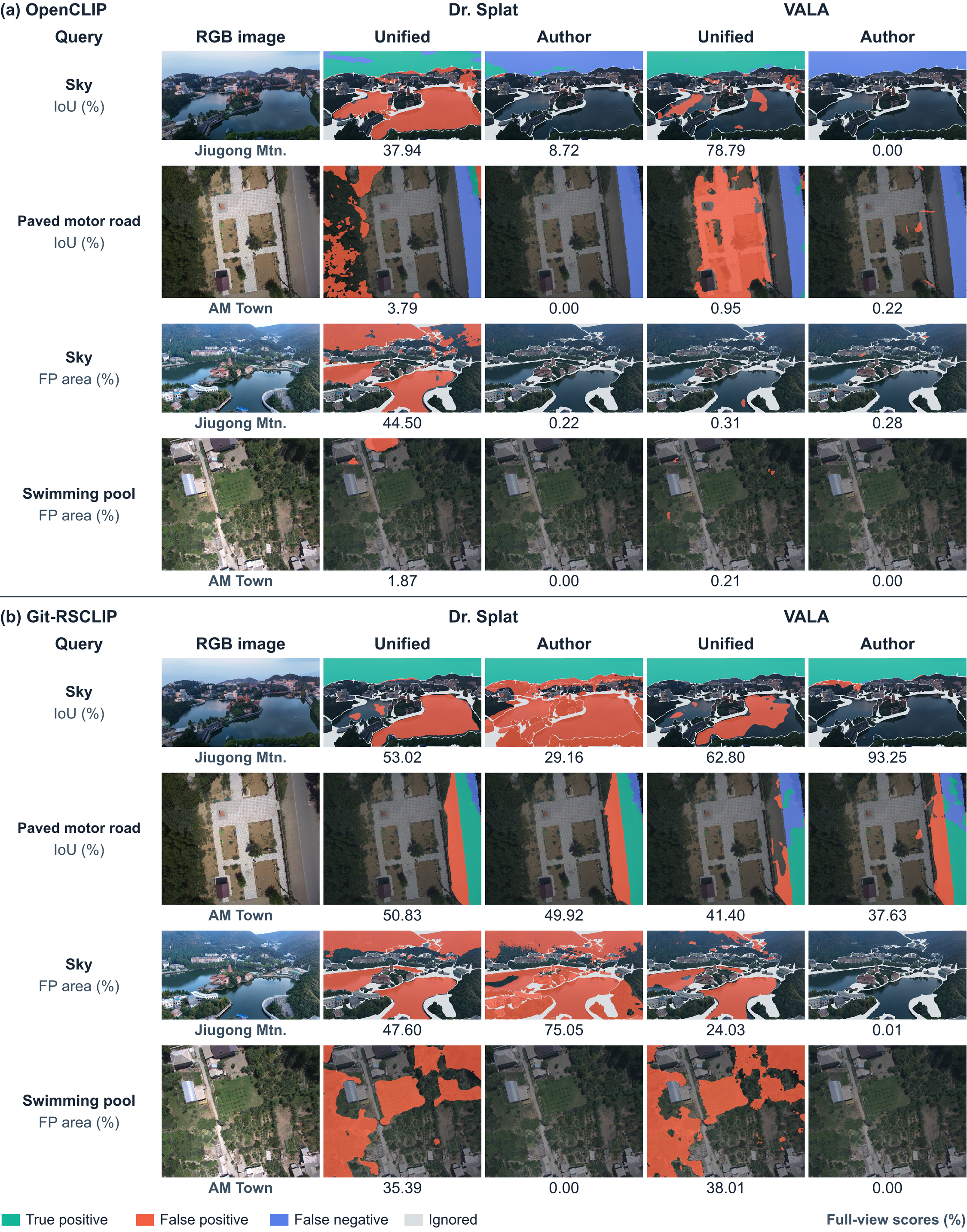}
  \caption{Decoding strategies for Dr.~Splat and VALA with (a) OpenCLIP and (b) Git-RSCLIP. Unified applies common postprocessing to pixelwise responses. Author uses each method's 3D Gaussian selection procedure and renders the resulting silhouette. For each encoder, the first two rows show IoU for visible targets and the last two show the false-positive area fraction for absent targets (\%). Teal, vermilion, blue and light gray indicate true positives, false positives, false negatives and ignored regions, respectively.}
  \label{fig:app-author}
\end{figure}

\clearpage
\begingroup
\setlength{\intextsep}{8pt plus 1pt minus 1pt}
\noindent\textbf{Query templates.}
Tables~\ref{tab:app-template-metrics} and~\ref{tab:app-template-scenes} supplement Table~\ref{tab:query-templates} in the main text with metrics for visible targets and per-scene results. For each of the five baselines, we compute responses to raw queries and to the four-template ensemble on the same rendered feature map. We retain each method's decoding procedure and the four negative reference terms (\emph{object}, \emph{things}, \emph{stuff}, \emph{texture}). LangSplatV2, Occam's~LGS and GOI each use the model from seed 0. Dr.~Splat and VALA retain the single models from the main experiments.

\begin{table}[!ht]
 \centering
 \caption{Results for visible targets when varying query templates with fixed models (\%, Git-RSCLIP). COS-GS uses four templates during training. Its results are averages over three seeds.}
 \label{tab:app-template-metrics}
 \small
 \setlength{\tabcolsep}{4pt}
 \renewcommand{\arraystretch}{1.07}
 \begin{tabular*}{\linewidth}{@{\extracolsep{\fill}}lrrrrrr@{}}
 \toprule
 \multirow{2}{*}{Method} & \multicolumn{2}{c}{F1 $\uparrow$} & \multicolumn{2}{c}{AP $\uparrow$} & \multicolumn{2}{c}{Boundary F1 $\uparrow$} \\
 \cmidrule(lr){2-3}\cmidrule(lr){4-5}\cmidrule(l){6-7}
 & Raw text & Four templates & Raw text & Four templates & Raw text & Four templates \\
 \midrule
 LangSplatV2 & 36.13 & 37.76 & 43.47 & 45.51 & 20.69 & 21.97 \\
 Occam's~LGS & 36.59 & 38.00 & 43.95 & 46.73 & 21.57 & 22.05 \\
 Dr.~Splat & 36.60 & 38.34 & 44.60 & 47.63 & 21.82 & 22.79 \\
 VALA & 36.07 & 37.85 & 43.96 & 46.61 & 20.85 & 21.52 \\
 GOI & 36.32 & 38.60 & 43.40 & 46.98 & 22.92 & 24.04 \\
 \midrule
 COS-GS & 43.78 & 49.34 & 49.10 & 52.78 & 28.63 & 32.34 \\
 \bottomrule
 \end{tabular*}
\end{table}

\begin{table}[!ht]
 \centering
 \caption{Per-scene mIoU under different text settings (\%, Git-RSCLIP). Each pair of rows for the first five methods uses a single model. For COS-GS, we distinguish training with raw text from training with four templates and report means over three seeds.}
 \label{tab:app-template-scenes}
 \small
 \setlength{\tabcolsep}{1.8pt}
 \renewcommand{\arraystretch}{1.04}
 \begin{tabular*}{\linewidth}{@{\extracolsep{\fill}}llrrrrrrr@{}}
 \toprule
 Method & Query & \shortstack{WHU\\Campus} & \shortstack{Jiugong\\Mountain} & Jiedaokou & AM Town & AM Valley & HK Airport & HK Island \\
 \midrule
 \multirow{2}{*}{LangSplatV2} & Raw text & 51.19 & 50.37 & 30.39 & 19.20 & 7.38 & 16.27 & 28.18 \\
 & Four templates & 53.77 & 45.74 & 38.24 & 17.08 & 10.29 & 16.48 & 28.63 \\
 \addlinespace[2pt]
 \multirow{2}{*}{Occam's~LGS} & Raw text & 51.79 & 48.44 & 29.99 & 16.21 & 11.91 & 18.15 & 27.21 \\
 & Four templates & 51.14 & 42.49 & 36.85 & 16.51 & 14.36 & 19.30 & 27.56 \\
 \addlinespace[2pt]
 \multirow{2}{*}{Dr.~Splat} & Raw text & 51.81 & 46.56 & 30.16 & 16.20 & 11.75 & 18.29 & 27.94 \\
 & Four templates & 51.65 & 43.23 & 36.56 & 16.28 & 15.06 & 19.27 & 28.17 \\
 \addlinespace[2pt]
 \multirow{2}{*}{VALA} & Raw text & 50.20 & 47.94 & 29.92 & 15.90 & 10.67 & 18.31 & 26.74 \\
 & Four templates & 51.02 & 44.41 & 36.21 & 16.48 & 13.30 & 19.17 & 26.47 \\
 \addlinespace[2pt]
 \multirow{2}{*}{GOI} & Raw text & 54.55 & 51.42 & 29.01 & 18.16 & 8.90 & 16.13 & 26.40 \\
 & Four templates & 56.09 & 46.31 & 36.70 & 17.88 & 12.57 & 18.28 & 27.11 \\
 \midrule
 COS-GS (raw training text) & Raw text & 68.04 & 73.91 & 41.61 & 25.43 & 24.74 & 18.63 & 27.14 \\
 \multirow{2}{*}{COS-GS (four templates)} & Raw text & 65.72 & 63.71 & 38.00 & 26.06 & 22.71 & 23.36 & 18.46 \\
 & Four templates & 64.96 & 71.96 & 44.38 & 28.46 & 25.29 & 27.89 & 32.59 \\
 \bottomrule
 \end{tabular*}
\end{table}

\begin{table}[!ht]
 \centering
 \caption{Mean IoU for three classes under different text settings (\%, COS-GS + Git-RSCLIP, three seeds). Each column uses the same target-visible views across settings, with counts in parentheses.}
 \label{tab:app-template-cases}
 \small
 \setlength{\tabcolsep}{3pt}
 \renewcommand{\arraystretch}{1.06}
 \begin{tabular*}{\linewidth}{@{\extracolsep{\fill}}llrrr@{}}
 \toprule
 Training & Query & \shortstack{HK Airport\\Roof (19)} & \shortstack{HK Airport\\Sedan (29)} & \shortstack{HK Island\\Green field (53)} \\
 \midrule
 Raw text & Raw text & 19.74 & 11.59 & 48.29 \\
 Four templates & Raw text & 74.23 & 2.38 & 55.36 \\
 Four templates & Four templates & 73.68 & 25.74 & 72.26 \\
 \bottomrule
 \end{tabular*}
\end{table}

\endgroup
\clearpage
\noindent\textbf{Comparison of decoding strategies.}
Fig.~\ref{fig:app-author} compares two decoding strategies for the same views. For the sky query at Jiugong Mountain, switching Dr.~Splat with OpenCLIP to 3D selection reduces the false-positive area fraction from $44.50\%$ to $0.22\%$ in the target-absent example. IoU in the target-visible example also falls from $37.94\%$ to $8.72\%$.

\end{document}